\documentclass{article} 

\usepackage{styles/arxiv/arxiv} 

\usepackage{amsmath,amsfonts,amssymb,amsthm,bm}
\usepackage[ruled,vlined]{algorithm2e}

\def\eqref#1{equation~\ref{#1}}

\def\1{\bm{1}}

\def\vc{{\bm{c}}}

\def\vg{{\bm{g}}}
\def\vh{{\bm{h}}}

\def\vr{{\bm{r}}}

\def\vv{{\bm{v}}}

\def\vx{{\bm{x}}}
\def\vy{{\bm{y}}}
\def\vz{{\bm{z}}}

\def\mB{{\bm{B}}}

\def\mE{{\bm{E}}}

\def\mI{{\bm{I}}}
\def\mJ{{\bm{J}}}

\def\mR{{\bm{R}}}

\def\mU{{\bm{U}}}

\DeclareMathAlphabet{\mathsfit}{\encodingdefault}{\sfdefault}{m}{sl}
\SetMathAlphabet{\mathsfit}{bold}{\encodingdefault}{\sfdefault}{bx}{n}

\usepackage[utf8]{inputenc} 
\usepackage[T1]{fontenc} 
\usepackage{hyperref} 
\usepackage{url} 
\usepackage{graphicx} 
\usepackage{subcaption} 
\usepackage{booktabs} 
\usepackage{natbib}
\usepackage{xcolor}
\usepackage[capitalize]{cleveref}

\begin{document} 

\title{CRPS-Var: Variational data assimilation of noisy and extremely sparse observations}

\author{
Anastasia Georgiou$^{1,*}$, 
Levente Klein$^{1,*}$,
Juan Nathaniel$^{2,*}$,
Gabby Nyirjesy$^{1}$,
Viatcheslav Gurev$^{1}$,
\And
Aishwarya Raman$^{3}$,
Bj\"orn L\"utjens$^{1}$,
Udaysankar Nair$^{4}$,
Sujit Roy$^{4,5}$,
Johannes Schmude$^{1,*}$,\And
Campbell Watson$^{1}$,
Manil Maskey$^{5}$,
Juan Bernabe Moreno$^{1}$,
Rahul Ramachandran$^{5}$ \\
$^{1}$ IBM Research \\
$^{2}$ Columbia University \\
$^{3}$ NASA Ames Research Center and Bay Area Environmental Research Institute, CA, USA \\
$^{4}$ Earth System Science Center, University of Alabama in Huntsville, AL, USA \\
$^{5}$ NASA Marshall Space Flight Center, Huntsville, AL, USA
\\[0.5em] 
$^{*}$ Equal contribution
}

\date{}
\maketitle

\begin{abstract}
Data assimilation (DA) combines observations and model forecasts to estimate the system state. 
We introduce CRPS-Var, a variational DA framework that leverages a stochastically forced forward model representing a conditional distribution over physically plausible future states. 
This allows DA to be reinterpreted as a search problem: identifying the forcing whose forecast best agrees with observations. 
Concretely, we implement our forward model as a generative model trained with the Continuous Ranked Probability Score (CRPS), a strictly proper scoring rule widely used in probabilistic state-of-the-art AI weather models. 
We find that CRPS-Var is particularly effective in the presence of sparse or noisy observations. 
That is, we obtain meaningful analysis increments from observation densities as low as 0.01\%, corresponding to a handful of measurements. 
Beyond robustness to sparse and noisy observations, the approach naturally yields state-dependent analyses without requiring difficult, explicit background-error covariance estimation. 
We evaluate CRPS-Var on several nonlinear dynamical systems, including Euler, shear flow, and shallow-water equations, and compare against variational baselines and architecture-matched diffusion- and flow-based baselines.
In sparse and noisy regimes, CRPS-Var achieves the lowest analysis RMSE in 10 of 15 settings, surpassed only by FlowDAS on PlanetSWE, where FlowDAS has a substantially stronger forecast prior. CRPS-Var remains competitive at higher observation densities, with stable analyses over long autoregressive rollouts.

\end{abstract}

\section{Introduction}

Data assimilation (DA) deals with the problem of reconciling dynamical models with observations. That is, given a numerical model and observations of some underlying system, both possibly afflicted with random or systematic errors, DA produces an improved estimate of a past, present, or future state of the system. DA was first developed in the context of numerical weather prediction \citep{Lorenc1986}. Yet modern applications transcend the geosciences so that DA now appears in seismology \citep{werner2011earthquake} or at the interface of experimental and computational fluid dynamics \citep{kellaris2024numerical}.


Traditional variational data assimilation methods such as 3D-Var \citep{barker2004three} are physics-driven optimizers of a global cost function. These DA methods have proven highly successful in operational settings, but rely on deep domain knowledge of the system to calculate massive background covariance matrices and assume a Gaussian error distribution \citep{bannister2017review}. 

Recently, probabilistic generative methods like Score-based Data Assimilation (SDA) \citep{rozet2023score} and FlowDAS \citep{chen2026flowdas} were proposed for DA: they sample analyses from learned distributions. These generative DA methods require costly iterative gradient guidance at inference time to remain measurement-consistent. 
Importantly, the quality and coverage of observation data strongly affect the performance of these DA methods, which can be increasingly challenging to apply in extremely sparse observation settings.

Meanwhile, probabilistic AI weather prediction has shifted away from diffusion-based models. 
State-of-the-art models 
now use the continuous ranked probability score (CRPS) for training and generating ensemble members without iterative denoising \citep{lang2026aifs,alet2025skillful,bonev2025fourcastnet,rasp2026weathernext,kossaifi2026demystifying}. 
CRPS  \citep{waghmare2025proper} measures the squared distance between the predicted cumulative distribution function and ground truth data. 
Given an ensemble of predictions $\vx_i$, $i \in \{1, \dots, M\}$ as well as some ground truth data $\vg$, the fair finite-ensemble estimator of CRPS is~\citep{hersbach2000decomposition,ferro2013fair,waghmare2025proper}
\begin{equation}\label{eq:crps}
    \mathcal{L}(\{\vx_i\}, \vg) = \frac{1}{M} \sum_i \vert \vx_i - \vg \vert - \frac{1}{2M(M-1)} \sum_{i \neq j} \vert \vx_i - \vx_j \vert.
\end{equation}
This CRPS loss can be used with any model architecture.
Despite their growing operational use in forecasting, including AIFS ENS~\cite{lang2026aifs}, CRPS-trained models have seen little use within DA.\footnote{Recent work has used such strictly proper scoring rules (not scoring rule-trained \textit{models}) to learn filtering distributions~\citep{bach2026psef}.}
This creates an opportunity to repurpose pretrained probabilistic forecasters for DA without training a separate DA-specific model.

Here, we introduce a CRPS based variational DA method, CRPS-Var, that optimizes the (latent) stochastic forcing inherent to CRPS-trained AI models. 
Latent optimization is established for inverse problems~\cite{benhamu2024dflow,bora2017csgm} and for DA~\cite{xiao2025vae,fan2026physically}; CRPS-Var differs in that the latent is the forecast model's own forcing, conditioned on the current state. 
Analysis increments are therefore flow-dependent without a background-error covariance or auxiliary model, and analyses remain within states the forecast model can generate.
Rather than optimizing directly over system states or forecast-error corrections, it identifies the latent stochastic realization whose trajectory best matches the observations.

Our contributions are as follows:
\begin{itemize}
\item A reformulation of variational data assimilation as optimization of the stochastic forcing underlying a learned probabilistic forecast model.  
\item The first data assimilation framework based on CRPS-trained forward models. This extends to DA an emerging class of probabilistic forecasters with cheaper inference than diffusion- and flow-based models~\cite{kossaifi2026demystifying,lang2026aifs}, without requiring a DA-specific model.

\item State-of-the-art overall performance in extremely sparse-observation (0.01\%) and high-noise settings, achieving the lowest analysis RMSE in 10 of 15 settings, while remaining competitive with variational methods at 1\% density. CRPS-Var also remains stable over autoregressive rollouts.

\end {itemize}


\section{Related work}
\subsection{Data assimilation}
AI-based approaches to DA can broadly be grouped into regression-based, variational,  and generative approaches. 
These methods differ in how analyses are inferred from observations: direct prediction, through optimization-based inference, or sampling from learned probabilistic models, respectively.
Recent regression-based approaches train neural networks to directly map available inputs (observations, forecasts, or both) to target states via supervised learning \citep{andrychowicz2023deep,allen2025end,alexe2024graphdop,gupta2026healda}.
As we focus on methods that do not require specifying observations at training time, we restrict the discussion below to variational and generative approaches.


\paragraph{Variational}
Variational DA formulates assimilation as a maximum a posteriori (MAP) optimization problem that balances a prior forecast with actual observations. 
The most commonly used classical approach is 3D-Var \citep{Lorenc1986,barker2004three}. 
In 3D-Var, the analysis state is obtained under Gaussian assumptions on background errors, with model uncertainty represented through a static and difficult-to-construct background-error covariance matrix.
Ensemble-variational methods such as 3D-EnVar instead estimate flow-dependent background-error covariances from forecast ensembles \citep{buehner2005envar}.
4D-Var \citep{LeDimet1986} extends the 3D-Var formulation by fitting observations across a temporal window.
Other DA approaches differentiate through forecast models~\citep{solvik20254dvar,hakim20264dvardiff}.
Unlike CRPS-Var, however, they operate on a \textit{deterministic} model and optimize the initial state directly.

Recent variational approaches have sought to integrate AI into variational DA.
Latent DA \citep{fan2026physically} optimizes a compact atmospheric state representation learned by an autoencoder. 
VAE-Var \citep{xiao2025vae} instead uses a variational autoencoder (VAE) to learn a latent representation of the analysis increment, i.e., the correction applied to the background forecast to obtain the final analysis state.
Assimilation is performed by optimizing this latent correction, thereby relaxing Gaussian error assumptions and explicit background-error covariance construction at the cost of generating a dataset of analysis increments and training a secondary model.



\paragraph{Generative}
SDA~\citep{rozet2023score} introduced a generative approach to trajectory inference. 
SDA learns a prior over dynamical trajectories and incorporates observations through guidance during sampling.
Subsequent work developed score-based methods for larger physical systems \citep{manshausen2025generative,andry2025appa}, alongside diffusion-based inpainting approaches \citep{huang2024diffda,majid2026ambient}.
While highly flexible, recent work has identified challenges propagating observational information from observed to unobserved regions in score-based DA \citep{suresh2026guided}. 
We see later that this limitation becomes particularly pronounced in very sparse observation settings.
More recently, FlowDAS \citep{chen2026flowdas} introduced a stochastic interpolant-based approach that learns transitions between successive states and incorporates observations during inference.



\subsection{CRPS as a training target}

Early probabilistic weather models were trained using diffusion \citep{price2023gencast}. Subsequent work showed that it is possible to train a model by directly optimizing CRPS. Given that this generates an ensemble in a single forward pass, it has arguably become the standard approach for ensemble forecasting in atmospheric physics \citep{kochkov2024neural,lang2026aifs,kossaifi2026demystifying,abdi2026hrrrcast}.
CRPS is the univariate special case of the Energy Score, which is closely related to maximum mean discrepancy (MMD)~\citep{sejdinovic2013equivalence}.

\subsection{Latent Variable Optimization for General Inverse Problems}
Optimizing latent codes in generative models to match observations is not new. 
Early work by~\citet{bora2017csgm} recovered images from sparse observations by optimizing latent codes of pretrained generators (VAEs and generative adversarial networks). 
Related ideas appear in GAN inversion \citep{xia2023gan} and more recently in D-Flow \citep{benhamu2024dflow}, which optimizes the noise of a pretrained flow model through differentiation of the generation process. 
These methods are formulated for general inverse problems rather than dynamical data assimilation. 
Unlike related variational methods Latent DA~\citep{fan2026physically} and VAE-Var~\citep{xiao2025vae}, which rely on separately trained latent generators, CRPS-Var directly inverts the forecast model itself, yielding a prior conditioned on the evolving physical state. 
Each objective evaluation requires only a single forecast-model forward pass rather than a differentiated iterative solve~\citep{benhamu2024dflow}.
CRPS-Var adopts this latent optimization within a variational DA setting, balancing agreement between a forecast and new observations.
\section{Methodology}
\label{sec:methodology}

We propose CRPS-Var, a variational DA framework built on a stochastically forced probabilistic forecast model.
The framework is agnostic to backbone architecture, provided the CRPS forecaster is differentiable and exposes a stochastic forcing.

\subsection{CRPS-Var Formulation}

Variational DA defines the optimal analysis state as 
\begin{equation}
    \vx^* =\arg\max\limits_{\vx}p(\vx|\vy,\vx_b),
\label{eq:MAP}
\end{equation} where $\vy$ are the observations and $\vx_b$ is the background state (model forecast). 
Maximizing~\cref{eq:MAP} is equivalent to minimizing the negative log posterior: 
\begin{equation}
    \mathcal{L}(\vx)=-\log p(\vy|\vx)-\log p(\vx\mid \vx_b) = \mathcal{L}_o + \mathcal{L}_b. 
\end{equation}
The first term, $\mathcal{L}_o$ is the loss due to observation misfit, and the second term, $\mathcal{L}_b$ encodes background information about the state.
For a comprehensive introduction to variational DA, we refer readers to \citet{Kalnay2002}.

In CRPS-Var, the state is generated by a stochastically forced probabilistic model $\vx=F_\theta(\vx_{t-n}:\vx_{t-1},\vz)$, 
where $F_\theta$ is a CRPS-trained forecast model that takes $n$ input timesteps $\vx_{t-n}:\vx_{t-1}$ and a stochastic forcing $\vz\sim \mathcal{N}(0,\mI)$ (i.e. latent noise).\footnote{Prior work has used a variety of stochastic-forcing parameterizations~\citep{kochkov2024neural,kossaifi2026demystifying,lang2026aifs}. 
In this work, we use a single parameterization (\cref{sec:experiments}) to focus on the DA methodology.}

\begin{figure}[t] 
\centering 
\includegraphics[width=0.5\columnwidth]{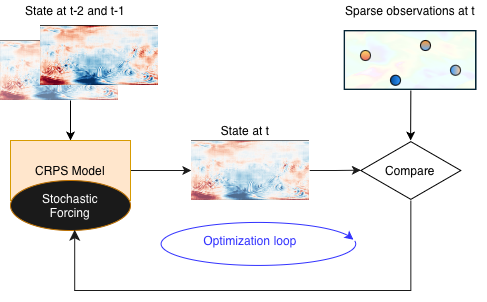} 
\caption{ CRPS-Var data assimilation approach: stochastic forcing noise optimization to match sparse observations. } 
\label{fig:architecture} 
\end{figure}

Because CRPS is a strictly proper scoring rule~\citep{gneiting2007proper}, a well-trained model targets, at the population optimum, the conditional marginal distribution of each output component given the input history; applied componentwise, CRPS does not uniquely identify the joint spatial dependence.
Varying $\vz$ generates different realizations from the conditional distribution represented by the forecast model, whose learned spatial structure reflects the training data dynamics.
DA can therefore be viewed as an optimization problem over this learned distribution: rather than correcting the high-dimensional state directly, CRPS-Var identifies the stochastic forcing whose generated forecast best explains the observations.
We perform MAP estimation over the latent stochastic forcing:
\begin{align}
    \vz^* \in \arg\max_\vz p(\vz \mid \vy, \vx_{t-n}{:}\vx_{t-1}), \\ \qquad \vx^* = F_\theta(\vx_{t-n}{:}\vx_{t-1}, \vz^*)
\end{align}
\Cref{fig:architecture} and \cref{alg:crps-var} summarize the CRPS-Var framework.

Assuming Gaussian observation errors, the observation loss term can be formulated as
\begin{equation} 
\mathcal{L}_o(\vz) = \frac{1}{2} \left(\vy-\mathcal{H}\!\left(F_\theta(\cdot \mid \vz)\right)\right)^T \mR^{-1} \left(\vy-\mathcal{H}\!\left(F_\theta(\cdot \mid \vz)\right)\right), 
\end{equation}
where $\mathcal{H}$ is the observation operator and $\mR$ is the covariance matrix encoding penalty for observation mismatch. 
Unlike classical variational DA, $\mR$ should not be interpreted solely as observation uncertainty because the mismatch is evaluated \textit{through} a probabilistic forecast model. Consequently, $\mR$ should reflect both observational \textit{and} model uncertainty.

Because the forecast model is driven by the normally distributed stochastic forcing $\vz$ (latent noise vector), the corresponding latent prior is
\begin{equation} 
\mathcal{L}_b(\vz)= \frac{1}{2}\vz^T \vz.
\end{equation}
This objective is the negative log posterior over $\vz$ up to an additive constant. 
We deliberately solve this latent MAP; the \textit{state-space} MAP adds a log-volume term $\tfrac12\log\det(\mJ_{F_\theta}^\top \mJ_{F_\theta})$ (see~\cref{sec:derivation}).


The resulting CRPS-Var optimization problem, formulated as this latent MAP, is 
\begin{equation} \vz^* \in \arg\min_\vz \left(\mathcal{L}_o(\vz) + \mathcal{L}_b(\vz) \right), \label{eq:practical-loss} \end{equation} 
and the final analysis state is $\vx^* = F_\theta(\cdot \mid \vz^*)$.



\begin{algorithm}[t] 
\caption{CRPS-Var} 
\label{alg:crps-var} 
\KwIn{Forecast model $F_\theta$; observations $\vy$; observation operator $\mathcal H$; observation covariance $\mR$; number of outer iterations $I$; learning rate $\eta$} 
\KwOut{Assimilated state $\vx^\star$} Initialize $\vz \leftarrow \vz_0 = \mathbf{0} \in \mathbb R^d$\; 
Construct $\mathcal L(\vz)=\mathcal L_b(\vz)+\mathcal L_o(\vz)$\; 
\For{$i \leftarrow 1$ \KwTo $I$}{ Compute $\nabla_{\vz}\mathcal L(\vz)$ by backpropagating through $F_\theta$\; 
$\vz \leftarrow \textsc{LBFGSStep} (\vz,\nabla_{\vz}\mathcal L(\vz),\eta)$\; } $\vz^\star \leftarrow \vz$\; 
$\vx^\star \leftarrow F_\theta(\vx_{t-n}:\vx_{t-1},\vz^\star)$\; 
\Return{$\vx^\star$} 
\end{algorithm}

\subsection{Practical Implementation}


In the absence of observation noise, 
we select an observation mismatch covariance $\mR$ based on the average forecast mean-squared error ($\mE_\text{model}$) of the pretrained model in normalized units multiplied by the natural variance of the training data,
\begin{equation}
    \mR = \sigma_\text{data}^2 \mE_\text{model} \mI.
\label{eq:Rmodel}
\end{equation}
This allows observational mismatches consistent with the expected forecast error of the model.

For noisy observations, we use
\begin{equation}
    \mR = \mR_{\mathrm{model}} + \gamma \mR_{\mathrm{obs}},
    \label{eq:rmodel_robs}
\end{equation} where $\mR_{\mathrm{model}}$ is the forecast-error covariance estimate described above, $\mR_{\mathrm{obs}}$ is the observation-error covariance used in standard variational DA, and $\gamma$ is a scalar hyperparameter determined empirically; under the independent additive-error model of~\cref{sec:derivation} both coefficients are one, so $\gamma$ empirically adjusts the $\mR_{\mathrm{obs}}$ contribution to account for uncertainty in the estimate of $\mR_{\mathrm{model}}$.

Optimization is performed directly in latent space using a gradient-based local optimizer (here, L-BFGS~\citep{liu1989lbfgs}). 
We initialize with $\vz=\mathbf{0}$, corresponding to the mode of the Gaussian latent prior used during CRPS training, and optimize for a set number of iterations.

\section{Experiments}
\label{sec:experiments}
We evaluate CRPS-Var against four baseline data-assimilation methods on three PDE systems from the Well benchmark suite~\citep{ohana2024well}: the Euler equations (multi-quadrant, periodic boundary conditions; $512\times512$), shear flow ($256\times512$), and the shallow water equations (PlanetSWE; $256\times512$). 
For each dataset we utilize two input time steps and one output step, subsampled at ten times the dataset's native temporal resolution (i.e. every tenth frame).
We use the same train, validation and test splits as in \citet{ohana2024well}. 

\paragraph{Forecast model.} 
For each dataset we train a single CRPS forecast model — a Vision Transformer variant (patch size 8, embedding dimension 768, depth 8) with axial temporal attention over the two input steps.
We use a ViT to align with DiT-based ATLAS-CRPS~\cite{kossaifi2026demystifying}; CRPS-Var itself is architecture agnostic.
We minimize a CRPS loss over a training ensemble of size 2. 
Ensemble diversity is supplied by Gaussian noise injected via adaptive layer normalization (4 noise channels, spatially downsampled by the patch size, giving a latent noise tensor of shape $4\times64\times64$ for Euler and $4\times32\times64$ for shear flow and PlanetSWE). 
All three forecast models are trained identically: Adam ($\text{lr}=5\times10^{-4}$), cosine-annealing factor of $10^{-2}$ with no warmup phase, for 50 epochs of 1600 batches each (micro-batch size 8 with 16 gradient-accumulation steps, effective batch size 128).
We do not use rollout tuning, skip connections, or assimilation-specific training modifications.

\paragraph{Metrics.} 
We report normalized root mean-squared error (RMSE),
computed per test sample over channels and grid points  in normalized units and averaged over all test samples.
We use per-channel z-score normalization with training statistics.
For figures focused on a single channel, RMSE is reported in physical units.

Forecast error magnitudes vary substantially across test samples. Absolute RMSE reductions conflate forecast difficulty and assimilation performance.
To account for differences in forecast difficulty across test samples, we report the percentage improvement in normalized RMSE relative to the forecast:
\begin{equation} 
I_i = 100 \times \frac{\mathrm{RMSE}^{(i)}_{\mathrm{forecast}} -\mathrm{RMSE}^{(i)}_{\mathrm{analysis}}} {\mathrm{RMSE}^{(i)}_{\mathrm{forecast}}}, 
\label{eq:percent_improvement}
\end{equation}
where $i$ indexes each test sample.
We report the mean percent improvement, $\frac{1}{N}\sum_{i=1}^{N} I_i$, across all test samples only for the variational approaches, which share the same forecast.
Significance is assessed with two-sided paired t-tests on per-sample normalized RMSE in~\cref{sec:signficance_testing}; this testing also covers the generative methods.

\paragraph{Baselines}
We compare CRPS-Var against four baselines: variational methods (3D-Var and VAE-Var) and generative methods (FlowDAS and a conditional variant of SDA).
Importantly, the variational methods use the same underlying CRPS-trained forecast model. 
Only the assimilation technique differs.
3D-Var optimizes a state increment using L-BFGS, with the background-error covariance matrix $\mB$ estimated via the NMC method~\citep{parrish1992nmc}.
VAE-Var~\citep{xiao2025vae} retains the same cost structure but replaces the background term with a variational-autoencoder prior over a latent control variable representing an analysis increment; we evaluate a CNN variant and the original Swin-Transformer architecture of~\citet{xiao2025vae}.
FlowDAS~\citep{chen2026flowdas} trains a stochastic-interpolant model and assimilates via guided stochastic integration.
SDA~\citep{rozet2023score} learns a score-based prior over short trajectory segments and samples entire trajectories jointly under observation guidance (i.e. it is a smoother). 
Since our setting is sequential one-step-ahead DA, we instead use a conditional variant, following the conditioned SDA baseline of~\citep{chen2026flowdas}: the score network is trained to denoise the target given clean preceding frames, and the observations are assimilated with SDA's likelihood guidance and Langevin correctors. 
We refer to this baseline throughout the paper as Conditional SDA.
Conditional SDA and FlowDAS match the CRPS forecaster's ViT architecture, two-frame inputs, and approximately 76M parameters, but process $2.5\times$, $1.5\times$, and $1.3\times$ as many training examples on Euler, PlanetSWE, and shear flow, respectively. 
Full implementation details are in~\cref{sec:baseline-details}.

\subsection{One step ahead assimilation}
All experiments in this section use a single assimilation cycle. 
We evaluate  100 random test samples.

\subsubsection{Observation density}
We vary the fraction of grid points observed, $\{1\%, 0.1\%, 0.01\%\}$, via random pixel masking. 
For reference, $0.01\%$ density corresponds to 13 observations per channel on the $256 \times 512$ grid of the shallow water and shear flow equations.
There is no observation noise. 
The covariance $\mR$ is set according to~\eqref{eq:Rmodel}. 
For SDA and FlowDAS, the assumed observation-error standard deviation is fixed at $\sigma_{\mathrm{obs}}=0.01$ in normalized units (\cref{app:sda} and~\cref{app:flowdas}).

\begin{figure*}[t] 
\centering 
\includegraphics[width=0.7\textwidth]{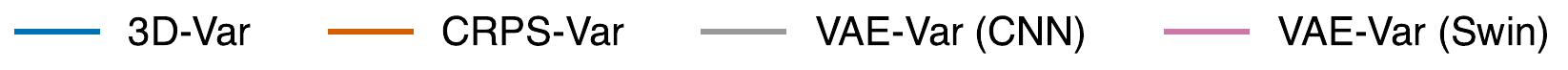} 
\vspace{0.5em} 
\begin{subfigure}[t]{0.32\textwidth} 
\centering 
\includegraphics[width=\textwidth]{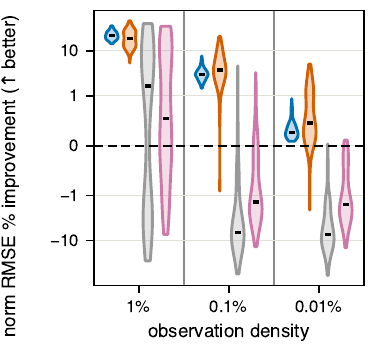} 
\caption{Euler} \label{fig:violin_euler_obsfrac} 
\end{subfigure}\hfill 
\begin{subfigure}[t]{0.32\textwidth} 
\centering 
\includegraphics[width=\textwidth]{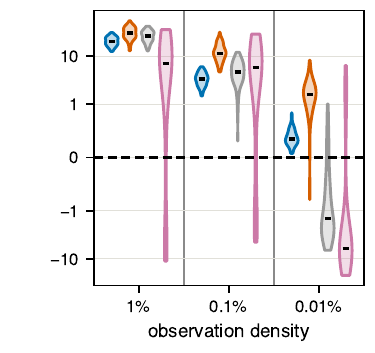} 
\caption{PlanetSWE} 
\label{fig:violin_planetswe_obsfrac} \end{subfigure}\hfill 
\begin{subfigure}[t]{0.32\textwidth} 
\centering \includegraphics[width=\textwidth]{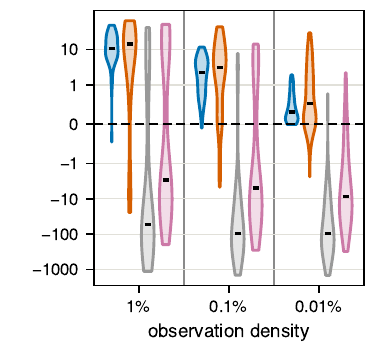} 
\caption{Shear flow} 
\label{fig:violin_shear_obsfrac} 
\end{subfigure} 
\caption{Per-sample normalized-RMSE percent improvement of the analysis over the forecast (Eq.~\ref{eq:percent_improvement}) for the variational methods at 1\%, 0.1\% and 0.01\% observation density. 
Higher is better; the dashed line marks no improvement.
Violins show the distribution over the 100 test samples; black bars mark medians. 
The $y$-axis is symmetric-logarithmic (linear within $\pm1\%$, logarithmic beyond).
}
\label{fig:violin_obs} 
\end{figure*}

Results are reported in~\cref{table:one_step_ahead_by_observation_density}, with CRPS-Var, Conditional SDA, and FlowDAS using matched ViT backbones.
Conditional SDA achieves the lowest error at 1\% observation density but degrades sharply as observations become sparser. 
Appendix~\cref{table:forecasting_performance} shows that its forecast-only error is substantially higher than that of the other methods; as observational information decreases, the analysis is increasingly influenced by a less accurate forecast prior.
At lower densities, CRPS-Var achieves the lowest RMSE in four of six settings\textemdash Euler and shear flow at both 0.1\% and 0.01\%\textemdash despite receiving less training exposure than the generative baselines.
FlowDAS performs best on PlanetSWE, where it has a lower forecast-only error than CRPS-Var (0.020 versus 0.027); recall it receives $1.5\times$ greater training exposure.
\Cref{fig:violin_obs} compares percent improvements for the variational methods, while~\cref{sec:signficance_testing} reports significance testing against all baselines.

\begin{figure}[t] 
\centering 
\begin{subfigure}{1.0\linewidth} 
\centering \includegraphics[width=\linewidth]{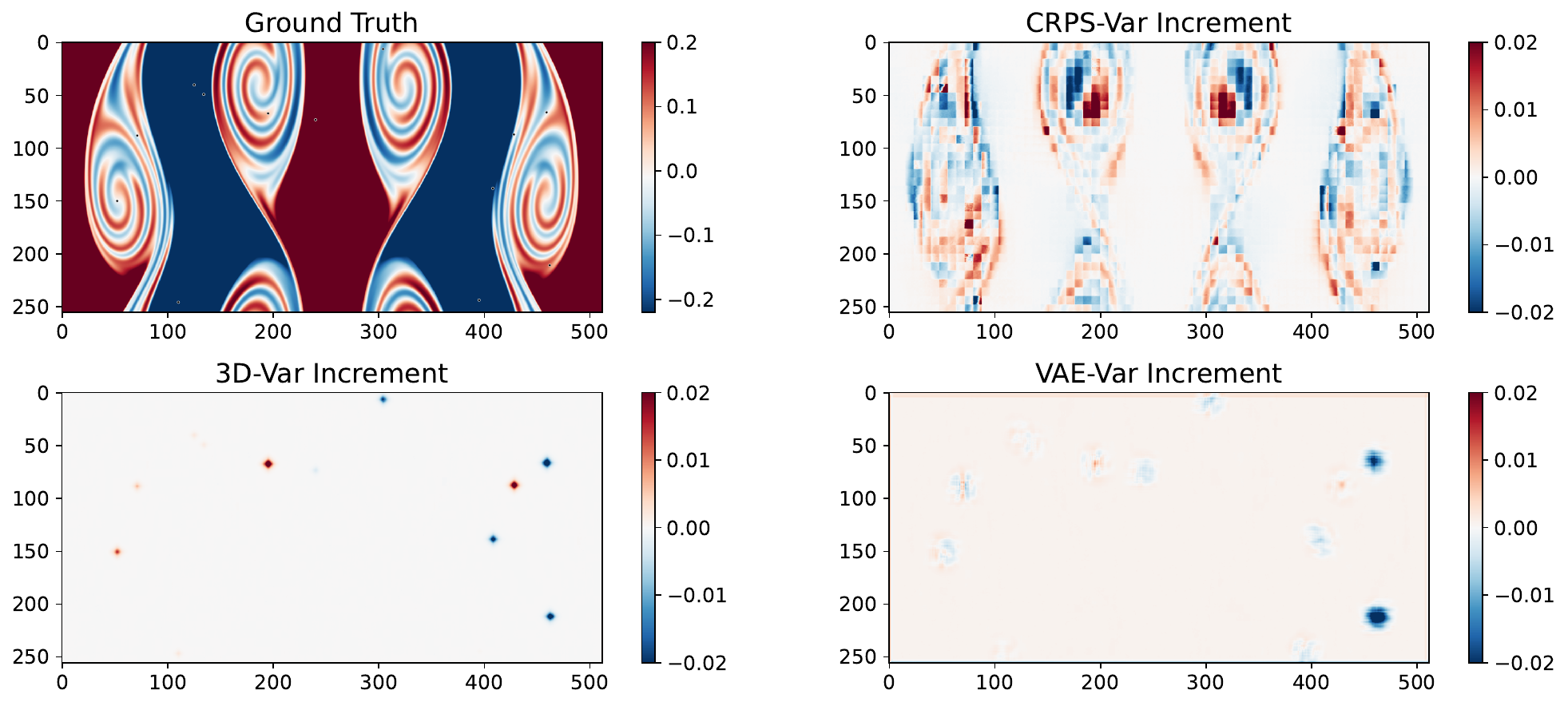} 
\caption*{(a) 0.01\% observation density} \end{subfigure} 
\vspace{0.5em} 
\begin{subfigure}{1.0\linewidth} 
\centering 
\includegraphics[width=\linewidth]{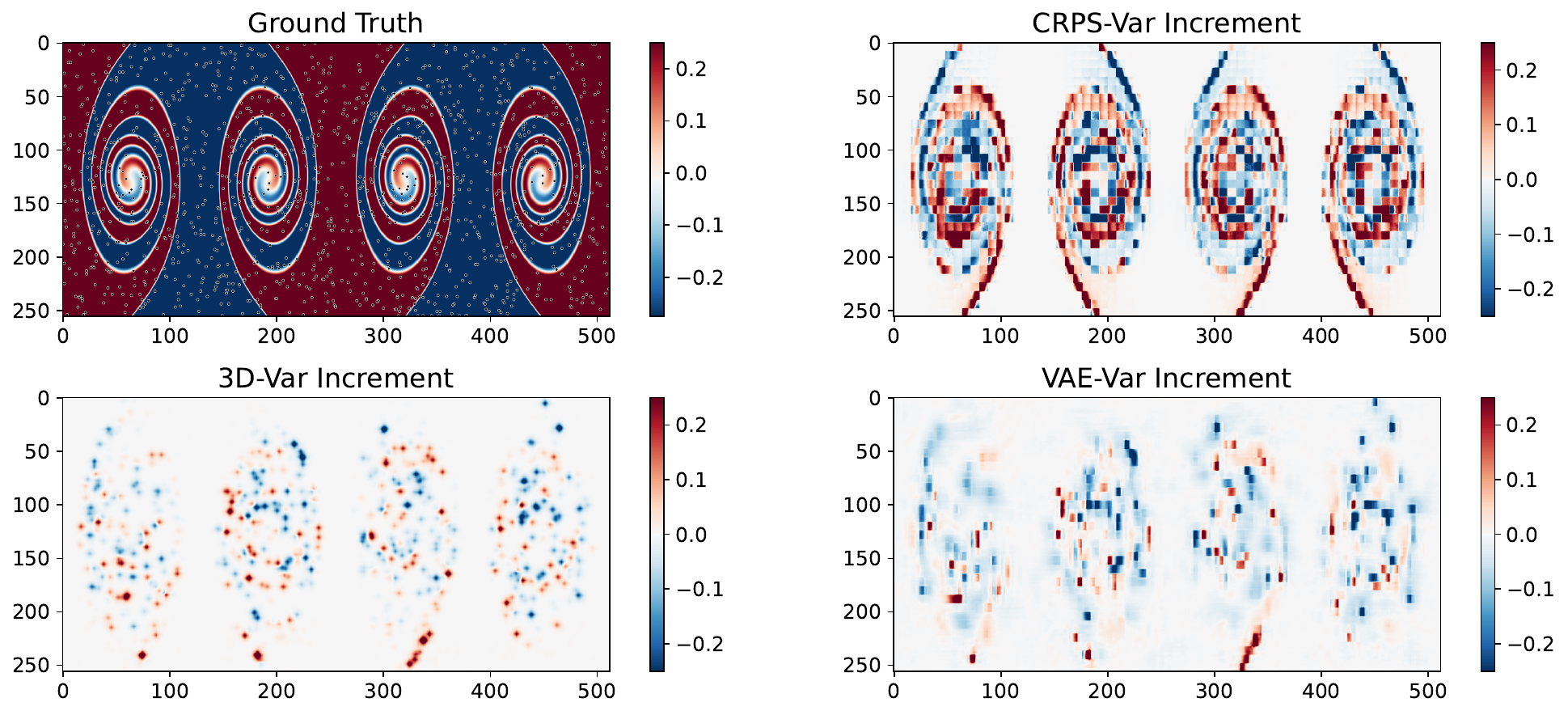} 
\caption*{(b) 1\% observation density} \end{subfigure} 
\caption{ Analysis increments on shear flow for variational DA with noiseless observations. Observations (white dots in the ground-truth field) are located at identical sensor positions across all methods. In (a), CRPS-Var is able to recover spatially extended analysis increments despite having only 13 observations per channel.  In (b), long-range analysis increments are recovered by both CRPS-Var and VAE-Var. The 3DVar correlation length scale was fit according to~\citep{descombes2015genbe} (see Appendix~\cref{app:3dvar}). Similar behavior was observed for the other datasets considered in this work (not shown).} 
\label{fig:DAmodels} 
\end{figure}

By optimizing the forecast model's stochastic inputs rather than the state directly, CRPS-Var restricts the analysis to outputs represented by the forecast model and produces spatially extended analysis increments from extremely sparse observations (shown for shear flow in~\cref{fig:DAmodels}). 
~\Cref{fig:sparse_examples} shows representative CRPS-Var one-step ahead analyses for each dataset.

\begin{table*}[tb]
    \centering
    \caption{Single cycle (one step ahead) assimilation performance over three sparse observation densities. Normalized RMSE is computed per test sample and averaged over the 100 test samples. Observations are noiseless. Bold indicates best performance (lowest RMSE); underline indicates second best.
    The RMSE of the CRPS-trained ViT forecast (i.e. without any DA) is 0.227, 0.027, and 0.086 for Euler, PlanetSWE, and shear flow, respectively; forecast-only errors for the independently trained generative baselines are reported in Appendix~\cref{table:forecasting_performance}. Significance testing is reported in~\cref{sec:signficance_testing}.}
    \begin{tabular}{l|lll|lll|lll}
    \toprule
    & \multicolumn{3}{c}{Euler} & \multicolumn{3}{c}{PlanetSWE} & \multicolumn{3}{c}{Shear flow} \\
    & 1\% & 0.1\% & 0.01\% & 1\% & 0.1\% & 0.01\% & 1\% & 0.1\% & 0.01\% \\
    \midrule
    Conditional SDA & \textbf{0.153} & 0.517 & 1.172 & \textbf{0.009} & 0.062 & 0.439 & \textbf{0.032} & 0.260 & 1.232 \\
    FlowDAS & 0.901 & 0.834 & 0.847 & 0.020 & \textbf{0.020} & \textbf{0.020} & 0.076 & \underline{0.080} & \underline{0.081} \\
    3D-Var & \underline{0.173} & \underline{0.219} & \underline{0.226} & 0.022 & 0.026 & 0.028 & 0.066 & {0.082} & 0.086 \\
    VAE-Var (CNN) & 0.202 & 0.237 & 0.239 & 0.020 & 0.026 & {0.028} & 0.096 & 0.119 & 0.122 \\
    VAE-Var (SWIN) & 0.203 & 0.229 & 0.230 & 0.025 & {0.025} & 0.029 & 0.072 & 0.086 & 0.090 \\
    CRPS-Var (ours) & 0.176 & \textbf{0.212} & \textbf{0.225} & \underline{0.019} & \underline{0.024} & \underline{0.027} & \underline{0.064} & \textbf{0.071} & \textbf{0.079} \\

    \bottomrule
    \end{tabular}
    \label{table:one_step_ahead_by_observation_density}
\end{table*}

\subsubsection{Noisy observations}
We fix observation density at 0.1\% and add Gaussian noise to the observations such that $\vy_\text{obs} = \vy_\text{truth} + \bm{\epsilon}$, $\bm{\epsilon} \sim \mathcal{N}(0, \alpha^2\bm{\sigma}_\text{truth}^2)$, with $\alpha \in {0.01, 0.05, 0.1}$ (1\%, 5\%, and 10\% of the natural data standard deviation).
Accordingly, 3D-Var uses $\mR=\mR_{\mathrm{obs}}$, consistent with standard practice (the background-error covariance is already represented by $\mB$; adding $\mR_{\mathrm{model}}$ would double-count background uncertainty). 
CRPS-Var and VAE-Var use~\cref{eq:rmodel_robs}. 
Because the value of $\mR_{\mathrm{model}}$ is uncertain, we empirically tune the relative observation-error contribution $\gamma$.
We find $\gamma=0.05$ using 10 randomly chosen samples and hold it fixed across all datasets and noise levels.
For SDA and FlowDAS, we set $\sigma_{\mathrm{obs}}=\alpha$.

\begin{figure*}[t] 
\centering 
\includegraphics[width=0.7\textwidth]{figures/violin_plots/violin_legend.pdf} 
\vspace{0.5em} 
\begin{subfigure}[t]{0.32\textwidth} 
\centering 
\includegraphics[width=\textwidth]{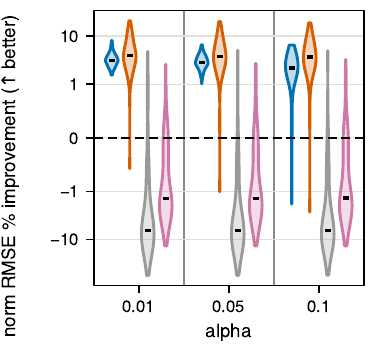} 
\caption{Euler} \label{fig:violin_euler_alpha} 
\end{subfigure}\hfill 
\begin{subfigure}[t]{0.32\textwidth} 
\centering 
\includegraphics[width=\textwidth]{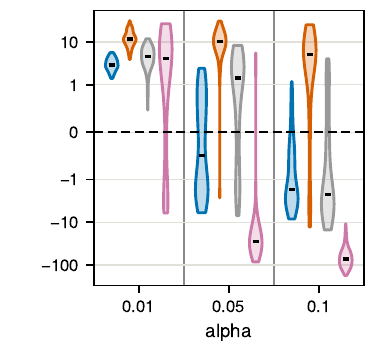} 
\caption{PlanetSWE} 
\label{fig:violin_planetswe_alpha} \end{subfigure}\hfill 
\begin{subfigure}[t]{0.32\textwidth} 
\centering \includegraphics[width=\textwidth]{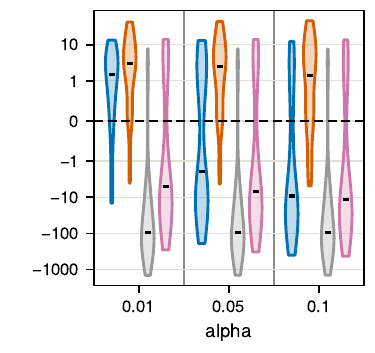} 
\caption{Shear flow} 
\label{fig:violin_shear_alpha} 
\end{subfigure} 
\caption{Per-sample normalized-RMSE percent improvement of the analysis over the forecast (Eq.~\ref{eq:percent_improvement}) for the variational methods at different $\alpha$ values.
Higher is better; the dashed line marks no improvement.
Violins show the distribution over the 100 test samples; black bars mark medians. 
The $y$-axis is symmetric-logarithmic (linear within $\pm1\%$, logarithmic beyond).
CRPS-Var keeps a positive median at every $\alpha$ on all three datasets.}

\label{fig:violin_alpha} 
\end{figure*}

At 0.1\% observation density, CRPS-Var achieves the lowest analysis RMSE on Euler and shear flow across all noise levels, while FlowDAS is best on PlanetSWE, where its forecast-only RMSE is lower (0.020 versus 0.027).
CRPS-Var nevertheless significantly improves upon its raw forecast across all three datasets, even at the highest noise level ($\alpha=0.1$; \cref{table:one_step_ahead_by_noise_level}).
We hypothesize that optimizing the forecast model's stochastic forcing, rather than the state directly, constrains analyses to the learned forecast distribution and limits overfitting to observation noise.
The percent-improvement distributions (\cref{fig:violin_alpha}) show that CRPS-Var is the only variational method maintaining a positive median across all noise levels and datasets, while the other variational methods increasingly struggle under higher observation noise, particularly on PlanetSWE and shear flow.
Paired t-tests confirm statistically significant reductions in mean RMSE relative to the unassimilated forecast across all noisy settings (\cref{sec:signficance_testing}).
Representative analyses are shown in~\cref{fig:noisy_examples}.


\begin{table*}[tb]
    \centering
    \caption{Single cycle (one step ahead) assimilation performance over various levels of observation noise ($\alpha=\{0.01, 0.05, 0.1\}$). Observation density is held at 0.1\%. Normalized RMSE is computed per test sample and averaged over the 100 test samples. Bold indicates best performance (lowest RMSE); underline indicates second best. The RMSE of the CRPS-trained ViT forecast (i.e. without any DA) is 0.227, 0.027, 0.086 for Euler, PlanetSWE, and shear flow, respectively; forecast-only errors for the independently trained generative baselines are reported in Appendix~\cref{table:forecasting_performance}. Significance testing is reported in~\cref{sec:signficance_testing}.}
    \begin{tabular}{l|lll|lll|lll}
    \toprule
    & \multicolumn{3}{c}{Euler} & \multicolumn{3}{c}{PlanetSWE} & \multicolumn{3}{c}{Shear flow} \\
    & 0.01 & 0.05 & 0.1 & 0.01 & 0.05 & 0.1 & 0.01 & 0.05 & 0.1 \\
    \midrule
    Conditional SDA & 0.541 & 0.549 & 0.577 & 0.062 & 0.091 & 0.119 & 0.261 & 0.286 & 0.325 \\
    FlowDAS & 0.842 & 0.833 & 0.838 & \textbf{0.020} & \textbf{0.020} & \textbf{0.020} & \underline{0.080} & \underline{0.080} & \underline{0.079} \\

    3D-Var & \underline{0.219} & \underline{0.219} & \underline{0.220} & {0.026} & {0.027} & {0.028} & {0.082} & {0.084} & {0.088} \\
    VAE-Var (CNN) & 0.237 & 0.237 & 0.237 & {0.026} & {0.027} & {0.028} & 0.119 & 0.119 & 0.119 \\
    VAE-Var (SWIN) & 0.229 & 0.229 & 0.229 & {0.026} & 0.034 & 0.045 & 0.086 & 0.087 & 0.089 \\
    CRPS-Var (ours) & \textbf{0.212} & \textbf{0.212} & \textbf{0.213} & \underline{0.024} & \underline{0.024} & \underline{0.026} & \textbf{0.072} & \textbf{0.071} & \textbf{0.072} \\



    \bottomrule
    \end{tabular}
    \label{table:one_step_ahead_by_noise_level}
\end{table*}

\subsubsection{Impact of various forecast trainings and architectures}

We assess the sensitivity of CRPS-Var to the architecture and CRPS loss variant of its underlying forecast model. 
In the base ViT architecture used above, model performance is affected by pixelation caused by the patch size used for model training. 
In addition to the default ViT with patch size 8, we evaluate three variants: a ViT with patch size 4, a dual-size ViT following \citet{kossaifi2026demystifying}, and a ViT trained with the spectral CRPS loss of \citet{kochkov2024neural} and patch size 4. 
We repeat the single-cycle, noiseless assimilation experiments at each observation density; results are reported in~\cref{table:crps_spectral}.
Reducing the patch size from 8 to 4 provides visually smoother predictions; however, the analysis error is significantly higher in every setting.
The dual-size ViT and the spectral loss improve RMSE at 1\% observation density (on Euler and PlanetSWE, and on Euler only, respectively) but degrade as observations become sparser, and are significantly worse than patch size 8 at 0.01\% density on all three datasets.
Overall, the ViT with patch size 8 and CRPS loss is the most balanced: it is never significantly outperformed at 0.1\% or 0.01\% density (paired $t$-tests in Appendix~\cref{sec:signficance_testing}), and is therefore used throughout this study.
Analysis increments for each of the four models are provided in Appendix~\cref{fig:forecast_quality}.


\begin{table*}[tb]
    \centering
    \caption{Single cycle (one step ahead) assimilation performance for different observation densities and over differing CRPS forecasts models. The normalized RMSE averaged over 100 test samples are reported and observations are noiseless. Bold indicates best performance (lowest RMSE); underline indicates second best.
    }
    \begin{tabular}{l|lll|lll|lll}
    \toprule
    & \multicolumn{3}{c}{Euler} & \multicolumn{3}{c}{PlanetSWE} & \multicolumn{3}{c}{Shear flow} \\
    & 1\% & 0.1\% & 0.01\% & 1\% & 0.1\% & 0.01\% & 1\% & 0.1\% & 0.01\% \\
    \midrule
    ViT, patch 8 & 0.176 & $\mathbf{0.212}$ & $\mathbf{0.225}$ & 0.019 & \underline{0.024} & $\mathbf{0.027}$ & \underline{0.064} & $\mathbf{0.071}$ & $\mathbf{0.079}$ \\
    ViT, patch 4 & 0.182 & 0.228 & 0.243 & 0.068 & 0.094 & 0.107 & 0.093 & 0.121 & 0.154 \\
    Dual-size ViT, patch 8 & \underline{0.163} & 0.264 & 0.304 & $\mathbf{0.016}$ & $\mathbf{0.023}$ & 0.030 & $\mathbf{0.063}$ & \underline{0.081} & \underline{0.098} \\
    Spectral loss, patch 4 & $\mathbf{0.139}$ & \underline{0.213} & \underline{0.261} & \underline{0.018} & 0.025 & \underline{0.029} & 0.075 & 0.099 & 0.122\\
    \bottomrule
    \end{tabular}
    \label{table:crps_spectral}
\end{table*}

\begin{figure*}[t] 
\centering 
\includegraphics[width=0.99\textwidth]{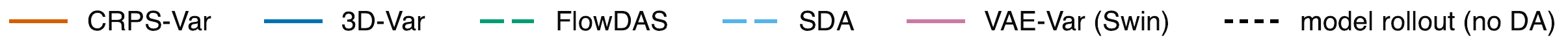} 
\vspace{0.5em} 
\begin{subfigure}[t]{0.32\textwidth} 
\centering 
\includegraphics[width=\textwidth]{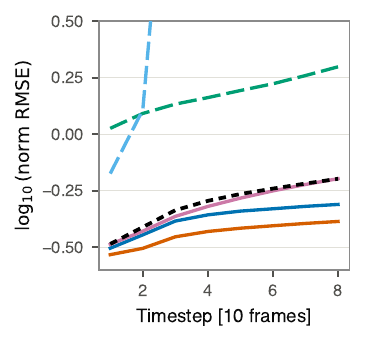} 
\caption{Euler} \label{fig:rollout_euler} 
\end{subfigure}\hfill 
\begin{subfigure}[t]{0.32\textwidth} 
\centering 
\includegraphics[width=\textwidth]{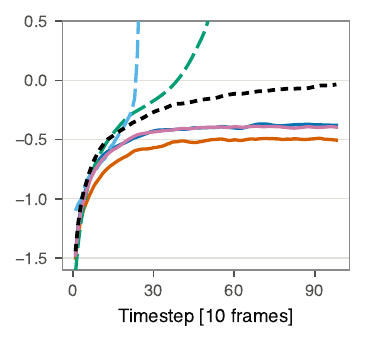} 
\caption{PlanetSWE} 
\label{fig:rollout_planetswe} \end{subfigure}\hfill 
\begin{subfigure}[t]{0.32\textwidth} 
\centering \includegraphics[width=\textwidth]{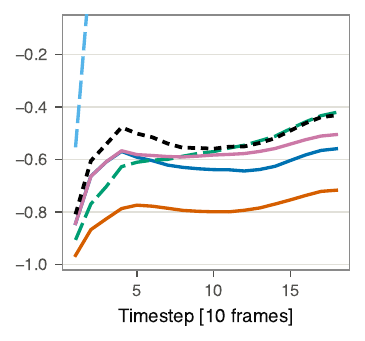} 
\caption{Shear flow} 
\label{fig:rollout_shear} 
\end{subfigure} 
\caption{ Long autoregressive rollouts for (a) Euler, (b) PlanetSWE, and (c) Shear flow. CRPS-Var analyses remain stable over extended forecasting horizons. At 0.1\% observation density and without observation noise. The model rollout is with the CRPS-trained ViT model used for the variational techniques. Curves aggregate $N=500,12,112$ test trajectories for Euler, PlanetSWE, and Shear flow, respectively.
At each lead time, the normalized RMSE is averaged across trajectories.
Recall that timesteps refer to the temporally subsampled trajectory (every 10th native Well frame), rather than native Well time.} 
\label{fig:rollout} 
\end{figure*}

\subsection{Rollout}
We additionally evaluate full autoregressive trajectories.
After each assimilation cycle, the analysis replaces the oldest frame in the context window, which remains fixed at two timesteps throughout the rollout.
Observations are fixed in space, noiseless, and at 0.1\% density.
CRPS-Var remains stable over these autoregressive rollouts and outperforms alternatives.
See~\cref{fig:rollout}.
Appendix~\cref{fig:euler_technique_matrix}--~\ref{fig:shearflow_technique_error_matrix_1p} present trajectory rollout visualizations for all methods at $0.1\%$ and $1\%$ observation densities.

\section{Conclusion}

CRPS-Var achieves the lowest analysis RMSE in 10 of 15 sparse- and noisy-observation settings, including every Euler and shear-flow setting.
The remaining five settings are on PlanetSWE, where FlowDAS has a stronger forecast prior.
CRPS-Var also maintains stable analyses over long autoregressive rollouts.
We postulate that this behavior is due to the models' state-conditioned distribution: rather than correcting the state directly, CRPS-Var identifies the stochastic forcing whose generated forecast best explains observations. 
As a result, analyses remain within the range of the learned forecast model, pulling sparse or noisy observations toward the nearest plausible state realizations rather than overfitting them.
Additionally, CRPS-Var is conditioned on the current state history, so dynamics enter directly rather than through a fixed error prior like other variational approaches (i.e. the mapping of the control variable to analysis increment in CRPS-Var is state-\textit{dependent} as opposed to state-\textit{independent} like 3D-Var and VAE-Var).
This benefit comes without extra machinery: unlike 3D-Var, it needs no explicit background error covariance matrix; unlike VAE-Var, it needs no additional generative model.
Conditional SDA is highly competitive at 1\% density but degrades sharply as observations become sparser. 

CRPS-Var inherits the strengths and weaknesses of the underlying forecast model. 
Since assimilation is performed by searching over the distribution represented by the pretrained model, the quality of the resulting analyses is ultimately limited by the quality and coverage of that learned distribution. 
Forecast states not represented by the training data or poorly modeled by $F_\theta$ can be challenging to recover through optimization of the stochastic forcing alone.


More broadly, CRPS-Var shows that one probabilistic model can support both forecasting and variational DA, yielding state-dependent analysis increments and strong performance under noisy or extremely sparse observations without explicit background-error covariance estimation.
Its architecture-agnostic formulation can extend compatible pretrained CRPS forecasters to DA without training a separate DA-specific model.
This is especially timely as CRPS forecasters enter operational use~\cite{lang2026aifs}.

\paragraph{Future work.}

Future work includes incorporating Jacobian volume corrections through matrix-free approximations~\citep{kramer2024matfree} and jointly optimizing stochastic forcing and initial conditions, combining CRPS-Var's probabilistic forcing inference with the initial-condition optimization used in long-window 4D-Var~\citep{hakim20264dvardiff}.
More expressive stochastic forcing parameterizations may further improve uncertainty representation, particularly for underdispersed CRPS models.
An important next step is evaluating CRPS-Var on real observational datasets and investigating whether explicit specification of the observation-error covariance $\mR$ remains necessary when models are trained directly on observations. 
Finally, CRPS-Var currently employs local optimization; multi-start, ensemble-based, or global optimization strategies may improve performance for highly multimodal objective function landscapes.

\subsection*{LLM Usage Statement}

Generative AI tools, including OpenAI ChatGPT, Anthropic Claude models, Microsoft Copilot, and an internal AI agent platform, were used during this research.
ChatGPT and Claude received the full manuscript for reviewer-style feedback, while these tools also assisted with drafting and editing, methodological and experimental-design feedback, literature discovery, and brainstorming.
AI tools assisted with software implementation and debugging, including code and figures based on code-generated and author-validated experimental data.
They also assisted with interpreting and presenting experimental results, claims, and conclusions under author direction.
All AI-assisted text, code, figures, derivations, and interpretations were independently reviewed, tested, validated, and revised by the authors, who take full responsibility for the reported work.

\bibliographystyle{unsrtnat} 
\bibliography{bib} 
\clearpage 
\appendix

\section{Additional Experiments}

\subsection{Forecasting performance}

We examine one-step-ahead forecasting performance to contextualize differences in final analysis error arising from independently trained forecast models.
Results in~\cref{table:forecasting_performance} are computed without data assimilation on the same 100 test samples used in the preceding experiments.
That is, these forecasts are generated with no observations.
For the CRPS-trained ViT, forecasts use the default latent forcing $\vz=\bf{0}$, consistent with the configuration used for 3D-Var and VAE-Var.

\Cref{table:forecasting_performance} shows that forecast quality varies substantially across methods and systems.
On PlanetSWE, FlowDAS has a lower forecast RMSE than the CRPS-trained ViT (0.020 versus 0.027), providing important context for its lower analysis errors in the sparse and noisy settings.
On shear flow, their forecast errors are nearly identical (0.085 versus 0.086), while CRPS-Var achieves lower analysis errors throughout the sparse and noisy regimes.
On Euler, despite processing approximately $2.5\times$ as many training examples, FlowDAS has substantially higher forecast RMSE than the CRPS-trained ViT (0.849 versus 0.227), and likewise produces higher analysis errors.
Conditional SDA exhibits a different pattern: despite poor forecast-only performance, it achieves the lowest analysis error at 1\% observation density, when observations are relatively dense.
Because the methods begin from forecast priors of differing quality and with differing potential for improvement, we use final analysis RMSE as the primary comparison and the forecast-only results to contextualize these differences.


\begin{table*}[ht]
    \centering
    \caption{Forecasting performance without data assimilation over the 100 test samples. Normalized RMSE is computed per test sample and averaged over the 100 test samples. 
    The CRPS-Trained ViT is best for Euler; FlowDAS is best for PlanetSWE. 
    FlowDAS and the CRPS-Trained VIT are comparable for shear flow. 
    For CRPS, the forecast uses $\mathbf{{z}}=\mathbf{0}$; SDA and FlowDAS are evaluated using one generated sample.}
    \begin{tabular}{l|lll}
    \toprule
    & Euler & PlanetSWE & Shear flow \\
    \midrule

    Conditional SDA (ViT) & 1.290 & 0.542 & 1.433 \\
    FlowDAS (ViT) & 0.849 & 0.020 & 0.085 \\
    CRPS (ViT) & 0.227 & 0.027 & 0.086 \\
    \bottomrule
    \end{tabular}
    \label{table:forecasting_performance}
\end{table*}

\subsection{Significance Testing}\label{sec:signficance_testing}

The test samples differ substantially in difficulty, and this variability is shared by all methods because every method is evaluated on the same 100 test samples.
The spread of the per-sample RMSE is therefore dominated by sample difficulty rather than by the assimilation method, and a comparison of mean RMSE alone can hide consistent differences between methods.
We therefore compare CRPS-Var with each method sample by sample.
We assume each sample is independent: Although multiple samples may originate from the same trajectory, the trajectories are long and the test samples are temporally subsampled.
For each setting, we compute the per-sample difference in normalized RMSE, $d_i = e_i^{\text{CRPS-Var}} - e_i^{\text{baseline}}$ for test sample $i$, and apply a two-sided paired $t$-test over the 100 test samples.
The null hypothesis is that the two methods have the same expected analysis error, $\mathbb{E}[d_i] = 0$.
The alternative hypothesis is that their expected errors differ, $\mathbb{E}[d_i] \neq 0$, in either direction.
When the null hypothesis is rejected ($p < 0.05$), the sign of the mean difference indicates which method has lower error: negative if CRPS-Var is better, positive if the baseline is better.
A two-sided test is used so that settings where CRPS-Var is significantly worse are detected as well as those where it is significantly better.
Each setting (a dataset at one observation density or noise level, against one baseline) is tested separately, so p-values are not corrected for multiple comparisons and each supports a conclusion about its own setting only.
Results are reported in~\cref{table:significance_by_observation_density,table:significance_by_noise_level}.

The tests support the conclusions drawn from~\cref{table:one_step_ahead_by_observation_density,table:one_step_ahead_by_noise_level}.
Across observation densities (\cref{table:significance_by_observation_density}), CRPS-Var has significantly lower error than both VAE-Var variants in every setting.
It also has significantly lower error than 3D-Var at 0.1\% and 0.01\% density on all three datasets.
At 1\% density, CRPS-Var is significantly better than 3D-Var on PlanetSWE, the difference is not significant on shear flow ($p=0.23$), and 3D-Var is slightly but significantly better on Euler ($p=0.038$).
Conditional SDA has significantly lower error than CRPS-Var at 1\% density on all three datasets, while CRPS-Var is significantly better at 0.1\% and 0.01\%, consistent with the sharp degradation of SDA as observations become sparser.
Compared with FlowDAS (ViT), CRPS-Var has significantly lower error on Euler at every density.
On PlanetSWE, CRPS-Var is significantly better at 1\%, while FlowDAS is significantly better at 0.1\% and 0.01\%.
On shear flow, CRPS-Var is significantly better at 1\% and 0.1\%, with no significant difference at 0.01\%.

Under observation noise (\cref{table:significance_by_noise_level}), CRPS-Var has significantly lower error than Conditional SDA, 3D-Var, and both VAE-Var variants at every noise level on all three datasets.
Compared with FlowDAS, CRPS-Var has significantly lower error on Euler and shear flow at every noise level, while FlowDAS has significantly lower error on PlanetSWE at every noise level.


\begin{table*}[ht]
    \centering
    \caption{CRPS-Var versus each baseline across observation densities (noiseless observations). $\Delta$: mean per-sample difference in normalized RMSE, CRPS-Var minus the baseline (negative means CRPS-Var is better). $p$: p-value of a two-sided paired $t$-test. Bold: CRPS-Var significantly better; underline: significantly worse ($p < 0.05$).}
    \resizebox{\textwidth}{!}{%
    \begin{tabular}{ll|lll|lll|lll}
    \toprule
    & & \multicolumn{3}{c}{Euler} & \multicolumn{3}{c}{PlanetSWE} & \multicolumn{3}{c}{Shear flow} \\
    Baseline & & 1\% & 0.1\% & 0.01\% & 1\% & 0.1\% & 0.01\% & 1\% & 0.1\% & 0.01\% \\
    \midrule
     Forecast only (no DA) & \scriptsize{$\Delta$} & $\mathbf{-0.051}$ & $\mathbf{-0.015}$ & $\mathbf{-0.0024}$ & $\mathbf{-0.0083}$ & $\mathbf{-0.0035}$ & $\mathbf{-0.00052}$ & $\mathbf{-0.022}$ & $\mathbf{-0.015}$ & $\mathbf{-0.0074}$ \\
    & \scriptsize{$p$} & \scriptsize{$1.5 \times 10^{-14}$} & \scriptsize{$9.7 \times 10^{-9}$} & \scriptsize{$2.1 \times 10^{-6}$} & \scriptsize{$1.6 \times 10^{-48}$} & \scriptsize{$2.3 \times 10^{-33}$} & \scriptsize{$7.1 \times 10^{-17}$} & \scriptsize{$0.0017$} & \scriptsize{$0.0042$} & \scriptsize{$0.024$} \\
    \midrule
    Conditional SDA & \scriptsize{$\Delta$} & $\underline{+0.023}$ & $\mathbf{-0.31}$ & $\mathbf{-0.95}$ & $\underline{+0.010}$ & $\mathbf{-0.038}$ & $\mathbf{-0.41}$ & $\underline{+0.032}$ & $\mathbf{-0.19}$ & $\mathbf{-1.2}$ \\
    & \scriptsize{$p$} & \scriptsize{$1.4 \times 10^{-12}$} & \scriptsize{$4.6 \times 10^{-42}$} & \scriptsize{$4.9 \times 10^{-46}$} & \scriptsize{$4.4 \times 10^{-40}$} & \scriptsize{$1.2 \times 10^{-23}$} & \scriptsize{$1.1 \times 10^{-30}$} & \scriptsize{$4.5 \times 10^{-9}$} & \scriptsize{$4.9 \times 10^{-19}$} & \scriptsize{$8.2 \times 10^{-40}$} \\
    FlowDAS & \scriptsize{$\Delta$} & $\mathbf{-0.73}$ & $\mathbf{-0.62}$ & $\mathbf{-0.62}$ & $\mathbf{-0.00088}$ & $\underline{+0.0035}$ & $\underline{+0.0065}$ & $\mathbf{-0.012}$ & $\mathbf{-0.0085}$ & $-0.0018$ \\
    & \scriptsize{$p$} & \scriptsize{$3.7 \times 10^{-36}$} & \scriptsize{$2.1 \times 10^{-65}$} & \scriptsize{$3.3 \times 10^{-67}$} & \scriptsize{$0.041$} & \scriptsize{$1.4 \times 10^{-12}$} & \scriptsize{$2.1 \times 10^{-22}$} & \scriptsize{$2.2 \times 10^{-4}$} & \scriptsize{$0.0017$} & \scriptsize{$0.43$} \\
    3D-Var & \scriptsize{$\Delta$} & $\underline{+0.0032}$ & $\mathbf{-0.0071}$ & $\mathbf{-0.0016}$ & $\mathbf{-0.0028}$ & $\mathbf{-0.0026}$ & $\mathbf{-0.00042}$ & $-0.0023$ & $\mathbf{-0.011}$ & $\mathbf{-0.0069}$ \\
    & \scriptsize{$p$} & \scriptsize{$0.038$} & \scriptsize{$7.2 \times 10^{-5}$} & \scriptsize{$1.3 \times 10^{-4}$} & \scriptsize{$1.3 \times 10^{-32}$} & \scriptsize{$4.0 \times 10^{-28}$} & \scriptsize{$1.2 \times 10^{-13}$} & \scriptsize{$0.23$} & \scriptsize{$0.0088$} & \scriptsize{$0.029$} \\
    VAE-Var (CNN) & \scriptsize{$\Delta$} & $\mathbf{-0.027}$ & $\mathbf{-0.025}$ & $\mathbf{-0.015}$ & $\mathbf{-0.0012}$ & $\mathbf{-0.0021}$ & $\mathbf{-0.00091}$ & $\mathbf{-0.031}$ & $\mathbf{-0.048}$ & $\mathbf{-0.043}$ \\
    & \scriptsize{$p$} & \scriptsize{$2.4 \times 10^{-42}$} & \scriptsize{$3.0 \times 10^{-24}$} & \scriptsize{$1.1 \times 10^{-47}$} & \scriptsize{$2.1 \times 10^{-25}$} & \scriptsize{$1.4 \times 10^{-29}$} & \scriptsize{$4.1 \times 10^{-38}$} & \scriptsize{$2.7 \times 10^{-22}$} & \scriptsize{$1.4 \times 10^{-20}$} & \scriptsize{$9.3 \times 10^{-27}$} \\
    VAE-Var (SWIN) & \scriptsize{$\Delta$} & $\mathbf{-0.027}$ & $\mathbf{-0.017}$ & $\mathbf{-0.0052}$ & $\mathbf{-0.0058}$ & $\mathbf{-0.0016}$ & $\mathbf{-0.0019}$ & $\mathbf{-0.0080}$ & $\mathbf{-0.015}$ & $\mathbf{-0.011}$ \\
    & \scriptsize{$p$} & \scriptsize{$9.0 \times 10^{-34}$} & \scriptsize{$1.8 \times 10^{-12}$} & \scriptsize{$3.1 \times 10^{-21}$} & \scriptsize{$1.0 \times 10^{-58}$} & \scriptsize{$6.0 \times 10^{-29}$} & \scriptsize{$8.2 \times 10^{-38}$} & \scriptsize{$4.4 \times 10^{-4}$} & \scriptsize{$6.1 \times 10^{-4}$} & \scriptsize{$3.5 \times 10^{-4}$} \\
    \bottomrule
    \end{tabular}}
    \label{table:significance_by_observation_density}
\end{table*}


\begin{table*}[ht]
    \centering
    \caption{CRPS-Var versus each baseline across observation noise levels $\alpha$ (0.1\% observation density). $\Delta$: mean per-sample difference in normalized RMSE, CRPS-Var minus the baseline (negative means CRPS-Var is better). $p$: p-value of a two-sided paired $t$-test. Bold: CRPS-Var significantly better; underline: significantly worse ($p < 0.05$).}
    \resizebox{\textwidth}{!}{%
    \begin{tabular}{ll|lll|lll|lll}
    \toprule
    & & \multicolumn{3}{c}{Euler} & \multicolumn{3}{c}{PlanetSWE} & \multicolumn{3}{c}{Shear flow} \\
    Baseline & & 0.01 & 0.05 & 0.1 & 0.01 & 0.05 & 0.1 & 0.01 & 0.05 & 0.1 \\
    \midrule
    Forecast only (no DA) & \scriptsize{$\Delta$} & $\mathbf{-0.016}$ & $\mathbf{-0.015}$ & $\mathbf{-0.014}$ & $\mathbf{-0.0035}$ & $\mathbf{-0.0030}$ & $\mathbf{-0.0015}$ & $\mathbf{-0.015}$ & $\mathbf{-0.015}$ & $\mathbf{-0.014}$ \\
    & \scriptsize{$p$} & \scriptsize{$1.5 \times 10^{-8}$} & \scriptsize{$7.8 \times 10^{-9}$} & \scriptsize{$9.1 \times 10^{-9}$} & \scriptsize{$3.0 \times 10^{-33}$} & \scriptsize{$9.9 \times 10^{-29}$} & \scriptsize{$2.5 \times 10^{-11}$} & \scriptsize{$0.0046$} & \scriptsize{$0.0055$} & \scriptsize{$0.0075$} \\
    \midrule
    Conditional SDA & \scriptsize{$\Delta$} & $\mathbf{-0.33}$ & $\mathbf{-0.34}$ & $\mathbf{-0.36}$ & $\mathbf{-0.038}$ & $\mathbf{-0.066}$ & $\mathbf{-0.093}$ & $\mathbf{-0.19}$ & $\mathbf{-0.21}$ & $\mathbf{-0.25}$ \\
    & \scriptsize{$p$} & \scriptsize{$2.8 \times 10^{-37}$} & \scriptsize{$4.9 \times 10^{-37}$} & \scriptsize{$3.3 \times 10^{-33}$} & \scriptsize{$1.2 \times 10^{-23}$} & \scriptsize{$2.1 \times 10^{-28}$} & \scriptsize{$6.1 \times 10^{-30}$} & \scriptsize{$3.6 \times 10^{-19}$} & \scriptsize{$3.1 \times 10^{-24}$} & \scriptsize{$1.3 \times 10^{-31}$} \\
    FlowDAS & \scriptsize{$\Delta$} & $\mathbf{-0.63}$ & $\mathbf{-0.62}$ & $\mathbf{-0.63}$ & $\underline{+0.0035}$ & $\underline{+0.0040}$ & $\underline{+0.0057}$ & $\mathbf{-0.0079}$ & $\mathbf{-0.0081}$ & $\mathbf{-0.0076}$ \\
    & \scriptsize{$p$} & \scriptsize{$1.5 \times 10^{-63}$} & \scriptsize{$5.3 \times 10^{-64}$} & \scriptsize{$9.0 \times 10^{-64}$} & \scriptsize{$1.7 \times 10^{-12}$} & \scriptsize{$1.5 \times 10^{-13}$} & \scriptsize{$3.5 \times 10^{-18}$} & \scriptsize{$0.0029$} & \scriptsize{$0.0031$} & \scriptsize{$0.0049$} \\
    3D-Var & \scriptsize{$\Delta$} & $\mathbf{-0.0072}$ & $\mathbf{-0.0070}$ & $\mathbf{-0.0072}$ & $\mathbf{-0.0027}$ & $\mathbf{-0.0031}$ & $\mathbf{-0.0019}$ & $\mathbf{-0.010}$ & $\mathbf{-0.013}$ & $\mathbf{-0.017}$ \\
    & \scriptsize{$p$} & \scriptsize{$1.2 \times 10^{-4}$} & \scriptsize{$4.8 \times 10^{-5}$} & \scriptsize{$7.3 \times 10^{-6}$} & \scriptsize{$3.5 \times 10^{-29}$} & \scriptsize{$3.0 \times 10^{-34}$} & \scriptsize{$6.0 \times 10^{-17}$} & \scriptsize{$0.010$} & \scriptsize{$0.0024$} & \scriptsize{$1.4 \times 10^{-4}$} \\
    VAE-Var (CNN) & \scriptsize{$\Delta$} & $\mathbf{-0.025}$ & $\mathbf{-0.025}$ & $\mathbf{-0.024}$ & $\mathbf{-0.0022}$ & $\mathbf{-0.0025}$ & $\mathbf{-0.0020}$ & $\mathbf{-0.048}$ & $\mathbf{-0.048}$ & $\mathbf{-0.047}$ \\
    & \scriptsize{$p$} & \scriptsize{$1.3 \times 10^{-23}$} & \scriptsize{$3.8 \times 10^{-25}$} & \scriptsize{$1.2 \times 10^{-25}$} & \scriptsize{$8.3 \times 10^{-30}$} & \scriptsize{$2.5 \times 10^{-34}$} & \scriptsize{$2.1 \times 10^{-21}$} & \scriptsize{$3.8 \times 10^{-21}$} & \scriptsize{$6.0 \times 10^{-20}$} & \scriptsize{$3.3 \times 10^{-19}$} \\
    VAE-Var (SWIN) & \scriptsize{$\Delta$} & $\mathbf{-0.017}$ & $\mathbf{-0.017}$ & $\mathbf{-0.016}$ & $\mathbf{-0.0020}$ & $\mathbf{-0.010}$ & $\mathbf{-0.020}$ & $\mathbf{-0.014}$ & $\mathbf{-0.015}$ & $\mathbf{-0.017}$ \\
    & \scriptsize{$p$} & \scriptsize{$8.2 \times 10^{-12}$} & \scriptsize{$2.1 \times 10^{-12}$} & \scriptsize{$9.8 \times 10^{-13}$} & \scriptsize{$2.9 \times 10^{-38}$} & \scriptsize{$1.2 \times 10^{-75}$} & \scriptsize{$1.1 \times 10^{-73}$} & \scriptsize{$6.2 \times 10^{-4}$} & \scriptsize{$4.6 \times 10^{-4}$} & \scriptsize{$1.2 \times 10^{-4}$} \\
    \bottomrule
    \end{tabular}}
    \label{table:significance_by_noise_level}
\end{table*}

We apply the same test to the forecast-model comparison of~\cref{table:crps_spectral}, comparing CRPS-Var using the default ViT with patch size 8 against CRPS-Var using each alternative forecast model on the same 100 test samples (\cref{table:significance_by_forecast_model}).
Reducing the patch size to 4 significantly increases the analysis error in every setting.
The dual-size ViT significantly improves on patch 8 at 1\% observation density on Euler and PlanetSWE, and the spectral loss on Euler only; both are significantly worse at 0.01\% density on all three datasets.
The ViT with patch size 8 is never significantly outperformed at 0.1\% or 0.01\% density, supporting its use as the most balanced forecast model.


\begin{table*}[ht]
    \centering
    \caption{CRPS-Var with the default forecast model (ViT, patch 8) versus each alternative forecast model across observation densities (noiseless observations). $\Delta$: mean per-sample difference in normalized RMSE, patch 8 minus the alternative (negative means patch 8 is better). $p$: p-value of a two-sided paired $t$-test. Bold: patch 8 significantly better; underline: significantly worse ($p < 0.05$).}
    \resizebox{\textwidth}{!}{%
    \begin{tabular}{ll|lll|lll|lll}
    \toprule
    & & \multicolumn{3}{c}{Euler} & \multicolumn{3}{c}{PlanetSWE} & \multicolumn{3}{c}{Shear flow} \\
    Forecast model & & 1\% & 0.1\% & 0.01\% & 1\% & 0.1\% & 0.01\% & 1\% & 0.1\% & 0.01\% \\
    \midrule
    ViT, patch 4 & \scriptsize{$\Delta$} & $\mathbf{-0.0071}$ & $\mathbf{-0.016}$ & $\mathbf{-0.019}$ & $\mathbf{-0.049}$ & $\mathbf{-0.071}$ & $\mathbf{-0.080}$ & $\mathbf{-0.029}$ & $\mathbf{-0.050}$ & $\mathbf{-0.075}$ \\
    & \scriptsize{$p$} & \scriptsize{$1.3 \times 10^{-4}$} & \scriptsize{$6.7 \times 10^{-9}$} & \scriptsize{$4.3 \times 10^{-7}$} & \scriptsize{$3.6 \times 10^{-53}$} & \scriptsize{$2.0 \times 10^{-56}$} & \scriptsize{$3.9 \times 10^{-59}$} & \scriptsize{$2.5 \times 10^{-9}$} & \scriptsize{$3.8 \times 10^{-17}$} & \scriptsize{$1.4 \times 10^{-16}$} \\
    Dual-size ViT, patch 8 & \scriptsize{$\Delta$} & $\underline{+0.012}$ & $\mathbf{-0.052}$ & $\mathbf{-0.080}$ & $\underline{+0.0028}$ & $+0.00012$ & $\mathbf{-0.0038}$ & $+0.00087$ & $\mathbf{-0.011}$ & $\mathbf{-0.019}$ \\
    & \scriptsize{$p$} & \scriptsize{$1.9 \times 10^{-12}$} & \scriptsize{$6.7 \times 10^{-31}$} & \scriptsize{$2.4 \times 10^{-22}$} & \scriptsize{$8.8 \times 10^{-29}$} & \scriptsize{$0.53$} & \scriptsize{$2.5 \times 10^{-20}$} & \scriptsize{$0.36$} & \scriptsize{$2.0 \times 10^{-6}$} & \scriptsize{$1.1 \times 10^{-4}$} \\
    Spectral loss, patch 4 & \scriptsize{$\Delta$} & $\underline{+0.036}$ & $-0.00026$ & $\mathbf{-0.036}$ & $-0.00018$ & $\mathbf{-0.0021}$ & $\mathbf{-0.0029}$ & $\mathbf{-0.011}$ & $\mathbf{-0.028}$ & $\mathbf{-0.044}$ \\
    & \scriptsize{$p$} & \scriptsize{$1.2 \times 10^{-25}$} & \scriptsize{$0.92$} & \scriptsize{$1.7 \times 10^{-4}$} & \scriptsize{$0.10$} & \scriptsize{$9.7 \times 10^{-31}$} & \scriptsize{$1.5 \times 10^{-20}$} & \scriptsize{$2.6 \times 10^{-14}$} & \scriptsize{$6.4 \times 10^{-20}$} & \scriptsize{$9.5 \times 10^{-20}$} \\
    \bottomrule
    \end{tabular}}
    \label{table:significance_by_forecast_model}
\end{table*}

\section{Latent MAP and State-Space MAP}
\label{sec:derivation}

CRPS-Var performs MAP estimation over the forecast model's stochastic forcing $\vz$, rather than the physical state $\vx$. Latent optimization with generative priors has previously been considered for inverse problems~\citep{bora2017csgm}. Here, we clarify the distinction between latent and state-space MAP and its connection to classical variational DA.

Fix the input history $\vh=(\vx_{t-n},\ldots,\vx_{t-1})$ and write $F_\theta(\vz)$ for $F_\theta(\vh,\vz)$. Let $\vz\sim\mathcal{N}(0,\mI)$ and $\vx=F_\theta(\vz)$.

For a possibly nonlinear observation operator $\mathcal{H}$, we assume independent additive Gaussian errors in observation space,
\begin{equation}
\begin{aligned}
    \vy &= \mathcal{H}(F_\theta(\vz))
        + \bm{\varepsilon}_m + \bm{\varepsilon}_o,\\
    \bm{\varepsilon}_m &\sim \mathcal{N}(0,\mR_m),
    \qquad
    \bm{\varepsilon}_o \sim \mathcal{N}(0,\mR_o),
\end{aligned}
\end{equation}
where the errors are mutually independent and independent of $\vz$. Marginalizing them gives
\begin{equation}
    p(\vy\mid\vz)
    =\mathcal{N}\bigl(
        \mathcal{H}(F_\theta(\vz)),\mR
    \bigr),
    \qquad
    \mR=\mR_m+\mR_o.
\end{equation}
Here, $\mR_m$ represents residual forecast-model uncertainty in observation space, while $\mR_o$ represents observation uncertainty. We assume $\mR$ is fixed and positive definite. 
Both covariance contributions have coefficients of 1 under this model. 
In practice, \cref{eq:Rmodel} approximates $\mR_m$ using marginal forecast MSE, and $\gamma$ adjusts the observation-error contribution to account for uncertainty in this estimate.

\paragraph{Latent MAP.}
Combining the Gaussian likelihood with the latent prior gives, up to an additive constant,
\begin{equation}
\begin{aligned}
    \mathcal{J}_{\mathrm{lat}}(\vz)
    &=\tfrac12
    \big(\vy-\mathcal{H}(F_\theta(\vz))\big)^\top
    \mR^{-1}\\
    &\quad\big(\vy-\mathcal{H}(F_\theta(\vz))\big)
    +\tfrac12\vz^\top\vz,\\
    \vz^*&\in\operatorname*{argmin}_{\vz}
    \mathcal{J}_{\mathrm{lat}}(\vz),
    \qquad
    \vx^*=F_\theta(\vz^*).
\end{aligned}
\label{eq:crps_var_final}
\end{equation}
Thus, $\mathcal{J}_{\mathrm{lat}}$ is the negative log posterior $-\log p(\vz\mid\vy)$ up to a constant. This is the objective used in \cref{alg:crps-var} and requires neither linearity of $\mathcal{H}$ nor injectivity of $F_\theta$.

\paragraph{Relation to state-space MAP.}
The generated state $\vx=F_\theta(\vz)$ lies in
$\mathcal{M}=F_\theta(\mathbb{R}^d)\subset\mathbb{R}^m$,
with $m>d$. Suppose $F_\theta$ is a smooth injective embedding with full-column-rank Jacobian $\mJ_{F_\theta}(\vz)$. The induced density on $\mathcal{M}$, relative to its $d$-dimensional volume measure, is
\begin{equation}
    p_{\mathcal{M}}\big(F_\theta(\vz)\big)
    =
    \frac{p_Z(\vz)}
    {\sqrt{\det\!\big(
    \mJ_{F_\theta}(\vz)^\top
    \mJ_{F_\theta}(\vz)\big)}}.
    \label{eq:area_formula}
\end{equation}

State-space MAP maximizes
$p(\vy\mid\vx)p_{\mathcal{M}}(\vx)$
over $\vx\in\mathcal{M}$. Since
$\mathcal{M}=F_\theta(\mathbb{R}^d)$,
we can reparameterize this constrained optimization as
\begin{equation}
    \vz_{\mathrm{state}}^*
    \in \operatorname*{argmax}_{\vz}
    p(\vy\mid F_\theta(\vz))\,
    p_{\mathcal{M}}(F_\theta(\vz)).
\end{equation}
Substituting \cref{eq:area_formula} and taking the negative logarithm gives the state-space objective, which separates into observation and background terms.

Under the Gaussian observation-space mismatch model, the observation term is
\begin{equation}
\begin{aligned}
    \mathcal{L}_O(\vz)
    &= -\log p(\vy\mid F_\theta(\vz))\\
    &= \tfrac12
    \big(\vy-\mathcal{H}(F_\theta(\vz))\big)^\top
    \mR^{-1}\\
    &\quad
    \big(\vy-\mathcal{H}(F_\theta(\vz))\big)
    +\mathrm{const}.
\end{aligned}
\end{equation}
The background term follows from the Gaussian latent prior and the pushforward density:
\begin{equation}
\begin{aligned}
    \mathcal{L}_B^{\mathrm{state}}(\vz)
    &= -\log p_{\mathcal{M}}(F_\theta(\vz))\\
    &= -\log p_Z(\vz)
    + \tfrac12\log\det\!\big(
    \mJ_{F_\theta}(\vz)^\top
    \mJ_{F_\theta}(\vz)\big)\\
    &= \tfrac12\vz^\top\vz
    + \tfrac12\log\det\!\big(
    \mJ_{F_\theta}(\vz)^\top
    \mJ_{F_\theta}(\vz)\big)
    +\mathrm{const}.
\end{aligned}
\end{equation}
Therefore, dropping additive constants, the state-space MAP objective is
\begin{equation}
\begin{aligned}
    \mathcal{J}(\vz)
    &= \mathcal{L}_O(\vz)
    + \mathcal{L}_B^{\mathrm{state}}(\vz)\\
    &= \mathcal{J}_{\mathrm{lat}}(\vz)
    + \tfrac12\log\det\!\big(
    \mJ_{F_\theta}(\vz)^\top
    \mJ_{F_\theta}(\vz)\big).
\end{aligned}
\label{eq:J_state}
\end{equation}
The additional term accounts for the local volume distortion of $F_\theta$. Because MAP estimates are not invariant under nonlinear reparametrization, latent and state-space MAP generally differ. CRPS-Var deliberately optimizes the former.

VAE-Var~\citep{xiao2025vae} similarly omits the Jacobian log-volume term, compensating heuristically through a dimensional rescaling of the latent background penalty. Unlike VAE-Var, whose latent variable represents a learned analysis increment, CRPS-Var optimizes the forecast model's stochastic forcing.
If $F_\theta$ is non-injective, the state-space density must account for multiple preimages, whereas the latent MAP objective remains unchanged. Thus, the geometric assumptions above are needed only for the state-space interpretation, not for CRPS-Var itself.

\paragraph{Connection to 3D-Var.}
Linearizing around $\vz=\bm{0}$ gives
$F_\theta(\vz)\approx\vx_b+\mJ_0\vz$, where
$\vx_b=F_\theta(\bm{0})$ and
$\mJ_0=\mJ_{F_\theta}(\bm{0})$.
For a differentiable observation operator, let
$\mJ_{\mathcal{H}}$ denote the Jacobian of
$\mathcal{H}$ evaluated at $\vx_b$.
Linearizing $\mathcal{H}$ around $\vx_b$ then gives
\begin{equation}
\begin{aligned}
    \delta\vx
    &=\mB\mJ_{\mathcal{H}}^\top
    \big(\mJ_{\mathcal{H}}\mB
    \mJ_{\mathcal{H}}^\top+\mR\big)^{-1}\\
    &\quad\big(\vy-\mathcal{H}(\vx_b)\big),
    \qquad
    \mB=\mJ_0\mJ_0^\top.
\end{aligned}
\end{equation}
Thus, locally, CRPS-Var produces a 3D-Var-form update with an implicit, low-rank background covariance $\mB$. Since $\mJ_0$ depends on the input history $\vh$, this covariance is state-dependent and requires no explicit covariance estimation.

\section{Forecasting Comparison}
\begin{figure*}[p] 
\centering 
\includegraphics[width=\linewidth]{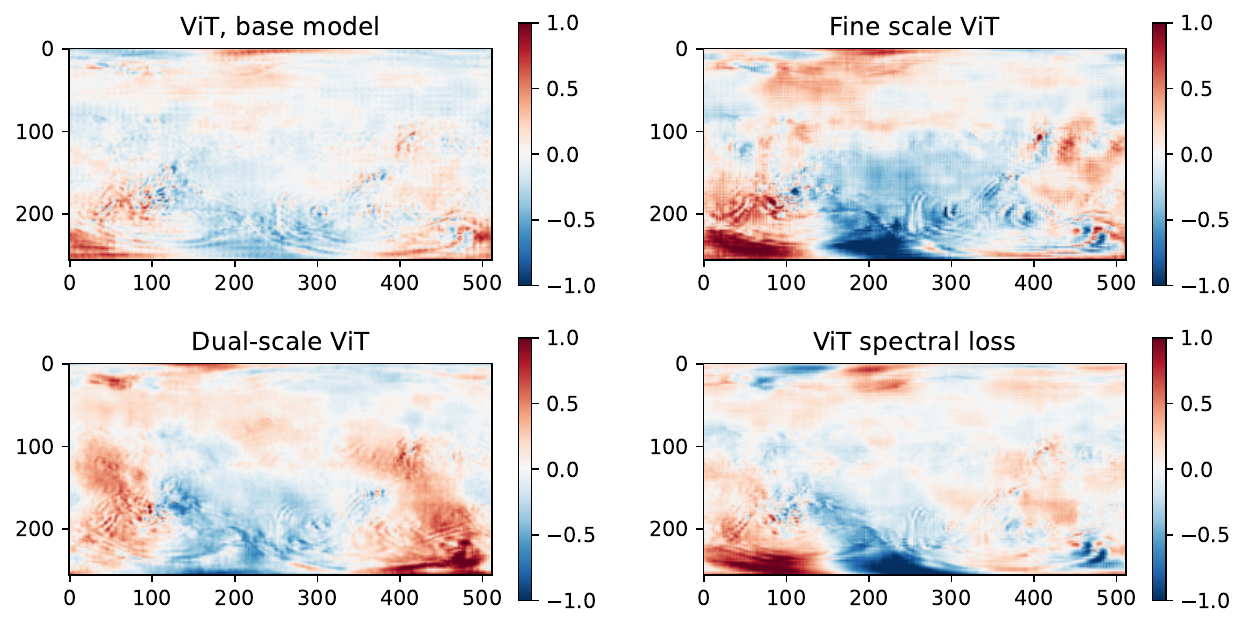} 
\caption{ Comparison of data assimilation analysis increment for original model with patch size 8, model with patch size 4, Dual ViT, and spectral loss for PlanetSWE dataset at  0.1\% observation density and noiseless observations. } 
\label{fig:forecast_quality} 
\end{figure*}

The performance  of the forecast has an impact on the overall DA effectiveness, especially with regards to generating new analysis states.
The base model used in this study is a ViT based model with a CRPS loss function. The CRPS loss is calculated as a point-wise (pixel by pixel) in grid-point space. 
Applied componentwise, the CRPS objective does not directly identify long-range or multiscale spatial dependence. In our models, this can be associated with block-like artifacts at the training patch scale.
As a consequence it can lead to a lack of spatial coherence. Furthermore, visualizing the forecast indicates blockiness at the size of the patch used for training. To minimize some of the image artifacts different training strategies were investigated:
\paragraph{ViT with CRPS loss}
The base model is a ViT model using a patch size 8, embedding dimension 768, depth 8 with an axial temporal attention over
two input steps. The  CRPS loss is minimized over a training ensemble of size 2 (evaluation ensemble
size 8). As documented previously, the ViT model suffers from blocky artifacts.  In~\cref{fig:forecast_quality} the first image shows the forecast increment (difference between forecast and ground truth) to highlight artifacts in the forecast image. 
\paragraph{Dual-scale ViT}

The dual-scale model was designed to work with finer patch size while keeping memory consumption under control and not increasing the dimensionality of the noise vector. It roughly follows the architecture of the ATLAS model by \citep{kossaifi2026demystifying}: Data is first tokenized with a patch size 4x4. These tokens are again tokenized with a patch size of 2x2 -- resulting in an effective patch size of 8x8 at the lowest resolution level. This data is then processed across 6 transformer blocks at an embedding dimension of 384. After a 2x upscaling via a learned linear transformation, the data is concatenated with the original tokens at 4x4 patch size. And the two are jointly decoded across another 4 transformer layers with a dimension of 384. Noise is only injected in the processor with a latent token size of 8x8.

\paragraph{Fine scale ViT}
The ViT model parameters were kept the same as for base model except the patch size was reduced to 4. While training takes significantly longer, the model forecasts show a much smoother variations where the blockiness is dominated by the 4 by 4 patches. 
\paragraph{ViT with spectral loss}
Finally for the ViT model with patch size 4 the CRPS loss function was replaced with a spectral loss function \citep{kochkov2024neural}. The spectral loss additionally penalizes discrepancies in longer-scale spatial variation. Qualitatively, the resulting forecasts exhibit reduced blockiness and finer-scale structure.

\section{Baseline Implementation Details}
\label{sec:baseline-details}

All models were trained on a single NVIDIA A100 GPU.

\subsection{CRPS-Var}

\paragraph{Optimization.}
Optimized with L-BFGS with a max of 30 iterations and learning rate of 10. We use the strong Wolfe line search, and all other parameters have been left as default.

\subsection{3D-Var}
\label{app:3dvar}

\paragraph{Control variable transform.}
3D-Var minimizes, over the increment $\delta \vx = \vx - \vx_b$ about a background $\vx_b$,
\begin{equation} \begin{aligned} \mathcal{J}(\delta \vx) &= \tfrac{1}{2}\,\delta \vx^\top \mB^{-1} \delta \vx \\ &\quad + \tfrac{1}{2}\, \big(\vy - \mathcal{H}(\vx_b + \delta \vx)\big)^\top \mR^{-1} \big(\vy - \mathcal{H}(\vx_b + \delta \vx)\big). \end{aligned} \end{equation}
which requires the inverse of the background error covariance matrix $\mB$. 
This matrix can rarely be represented explicitly: for PlanetSWE ($3 \times 256 \times 512$) it is roughly a $393\text{K} \times 393\text{K}$ matrix.
We therefore use the factorization $\mB = \mU\mU^\top$ and change variables to $\vx = \mU\vv + \vx_b$, giving
\begin{equation} \begin{aligned} \mathcal{J}(\vv) &= \tfrac{1}{2}\,\vv^\top \vv \\ &\quad+ \tfrac{1}{2} \big(\vy - \mathcal{H}(\mU\vv + \vx_b)\big)^\top \mR^{-1} \big(\vy - \mathcal{H}(\mU\vv + \vx_b)\big). \end{aligned} \end{equation}
Therefore only the action of $\mU$ on $\vv$ is required; $\mB^{-1}$ is never formed.
Following GEN\_BE~\citep{descombes2015genbe}, originally
formulated for weather and here adapted to generic PDEs, we use
\begin{equation}
\mU = \mathbf{\Sigma}\,\mU_{\text{physical}}\,\mU_{\text{vertical}}\,\mU_{\text{horizontal}},
\end{equation}
with $\mU_{\text{horizontal}}$ spreading increments spatially,
$\mU_{\text{vertical}}$ correlating vertical levels, $\mU_{\text{physical}}$
coupling physical variables, and $\mathbf{\Sigma}$ setting the local error magnitude. Factors are
applied right to left.

\paragraph{Error samples.}
The factors are estimated from error samples generated using the NMC method~\citep{parrish1992nmc}. 
Originally developed for numerical weather prediction using 48\,h and 24\,h forecasts valid at the same time, we adapt the procedure to our PDE setting using lead-2 and lead-1 forecasts. 
Because trajectories are subsampled by a factor of 10, these correspond to lead times of $20$ and $10$ frames.
We generate $10{,}000$ error sample pairs with histories drawn from the training split. 

\paragraph{Components.} We implement the components of $\mU$ as the following:
\begin{itemize}
    \item $\mathbf{ U_{horizontal}}$: horizontal correlations are assumed Gaussian, $\rho(r) = \exp(-r^2/8s^2)$~\citep{descombes2015genbe}. Per-channel length scales $s$ are optimized by fitting this model to the sample correlations at lags $r \in \{1,2,4,8,16,32\}$ grid points (median over lags, clamped to $[2, \min(H,W)/4]$), and are applied as a variance-preserving recursive filter~\citep{purser2003recursive}. 
    \item $\mU_{\text{vertical}}$: $\mathbf{I}$ for the 2D systems considered in this work. (For 3D systems, it is the Cholesky factor of the empirical vertical covariance; NWP practice more commonly uses the leading empirical orthogonal functions.)
    \item $\mU_{\text{physical}}$: Cholesky factor of the inter-channel error correlation matrix, capturing dependencies between channels. GEN\_BE estimates physical balances through control-variable regressions; we instead use a purely data-driven statistical balance that does not assume governing equations.
    \item $\mathbf{\Sigma}$: diagonal, holding the per-channel, spatially varying standard
    deviation of the error samples (averaged over the time axis).

\end{itemize}

\paragraph{Optimization.}
The background $\vx_b$ is created via a single forward pass of the CRPS-trained model on the current input frames, denormalized to physical units, with its stochastic forcing held at $\vz = \mathbf{0}$ throughout. 
The control variable is initialized at $\vv = \mathbf{0}$, so the first iterate is the background itself. 
We minimize $\mathcal{J}(\vv)$ with L-BFGS: 50 outer iterations,  history size 10, learning rate $1$, strong Wolfe line search, all other parameters default.


\subsection{VAE-Var}

\paragraph{Control variable transform.}
VAE-Var~\citep{xiao2025vae} replaces the linear factorization $\mB = \mU\mU^\top$ with a learned nonlinear decoder. 
The cost function \textit{in practice} is unchanged from 3D-Var (again omitting a log determinant as described in~\citep{xiao2025vae}), but the control variable transform becomes
\begin{equation}
\vx = \vx_b + \mathcal{D}(\vv),
\end{equation}
where $\mathcal{D}$ is the decoder of a VAE trained on NMC error samples.
The control variable $\vv$ is now the VAE latent.

\paragraph{Error samples.}
The VAE is trained on the same NMC error samples described for 3D-Var, with a maximum of $100{,}000$ pairs normalized per channel. 

\paragraph{Training.}
The training loss is
\begin{equation}
L = \text{MSE}/(2\sigma)^2+\text{KLD} 
\end{equation}
with both terms summed over grid points, $\sigma = 2$, and using the Kullback-Leibler divergence (KLD) and mean square error (MSE). 
We use Adam with learning rate $10^{-4}$ and cosine annealing to $10^{-6}$, batch size 16 (except Euler is run with batch size 8), and 10 epochs.

\paragraph{Architectures.}
We consider two VAE architectures, listed in~\cref{tab:vae-arch}. 

\emph{CNN.} A 3D convolutional encoder--decoder with kernel $[3,3]$ and stride $(2,2)$ for spatial downsampling; each block is convolution, batch normalization and ReLU. 
The decoder mirrors the encoder widths.

\emph{Swin Transformer.} Following~\citet{xiao2025vae}, we use a Swin-UNet-style encoder--decoder using windowed multi-head self-attention with shifted windows and relative position bias in place of convolution. 
Input channels are lifted to 32 by a $1 \times 1$ convolution, then a $2 \times 2$ patch embedding is followed by Swin stages of width 96, depths $[2,2,2]$ and heads $[3,6,12]$, with two \texttt{PatchMerging} downsampling steps; window size 8, absolute positional embedding, pre-norm. 
A global-attention module (LG-net, width 768) acts as the bottleneck at the coarsest resolution. 
Skip connections are internal to the encoder and decoder U-Nets; none bridge the latent bottleneck. 

\begin{table*}[ht]
\centering
\caption{VAE architectures per system. State and latent shapes are $C \times H \times W$;
encoder widths apply to the CNN only. All models use two latent channels, 10 epochs, Adam at
$10^{-4}$ with cosine annealing, $\sigma_{\mathrm{rec}} = 2$.}
\small
\begin{tabular}{lllllrr}
\toprule
System & State & Arch. & Latent & Enc.\ widths & Params \\
\midrule
Euler        & $5 \times 512 \times 512$ & CNN  & $2 \times 64 \times 64$  & 64, 128, 256, 512 & $3.14$M  \\
             &                           & Swin & $2 \times 64 \times 64$  & ---               & $97.7$M  \\
PlanetSWE    & $3 \times 256 \times 512$ & CNN  & $2 \times 32 \times 64$  & 64, 128, 256, 512 & $3.13$M  \\
             &                           & Swin & $2 \times 32 \times 64$  & ---               & $88.3$M  \\
Shear flow   & $4 \times 256 \times 512$ & CNN  & $2 \times 64 \times 128$ & 64, 128, 256      & $0.76$M  \\
             &                           & Swin & $2 \times 32 \times 64$  & ---               & $88.3$M   \\
\bottomrule
\end{tabular}
\label{tab:vae-arch}
\end{table*}

\paragraph{Optimization and Assimilation.}
We initialize $\vv$ at $\mathbf{0}$ and $\mathcal{J}(\vv)$ is minimized with L-BFGS: 30 outer iterations, learning rate $1$, strong-Wolfe line search, and all other parameters left as default.
The stochastic forcing of the CRPS-trained ViT model is held at $\vz=\mathbf{0}$ when creating the background.

Unlike 3D-Var, VAE-Var optimizes through a learned nonlinear decoder, which provides an imperfect representation of background errors.
We therefore use the same effective observation-mismatch covariance as CRPS-Var, $\mR=\mR_{\mathrm{model}}+\gamma\mR_{\mathrm{obs}}$.
In preliminary experiments, using $\mR=\mR_{\mathrm{obs}}$ alone yielded higher
analysis RMSE (results not shown).





\subsection{Conditional SDA}
\label{app:sda}

\paragraph{Prior.}
Based on score-based data assimilation~\citep{rozet2023score}. The training dataset takes two input frames $(\vx_{k-1}, \vx_k)$ as conditioning $\vc_k$ and one target frame $\vx_{k+1}$. 
The Variance Preserving Stochastic Differential Equation (VP-SDE) corruption is
\begin{equation}
\vz_t = \mathbf{\mu}(t)\,\vx_{k+1} + \mathbf{\sigma}(t)\,\epsilon, \qquad \epsilon \sim \mathcal{N}(0, \mathbf{I}),
\qquad t \sim \mathcal{U}(0,1),
\end{equation}
with a cosine schedule and $\eta = 10^{-3}$.
The model is trained to predict the noise:
\begin{equation}
\mathcal{L}_{\mathrm{SDA}} = \mathbb{E}_{t,\epsilon}
\Big[\big\|\epsilon_\theta(\vz_t, t, \vc_k) - \epsilon\big\|_2^2\Big].
\end{equation}
Conditional SDA uses $\vc_k = (\vx_{k-1}, \vx_k)$ and learns $p(\vx_{k+1} \mid \vx_{k-1}, \vx_k)$: only the target frame is noised, and history enters cleanly. 
This differs from the original implementation of~\citet{rozet2023score} who set $\vc_k = \varnothing$ and learn the unconditional score over windows of $2k+1$ consecutive states and compose these local scores to sample an entire trajectory jointly (in our single-step case, it would learn $p(x_{k+1})$).
Conditional SDA is instead a FlowDAS-style autoregressive filter whose transition prior is a history-conditioned SDA score model, sampled and guided as in SDA; FlowDAS uses a similar conditioned SDA baseline~\cite{chen2026flowdas}.

 \paragraph{Architecture.} 


Matches the CRPS-Trained ViT. Patch size 8, embedding dimension 768, depth 8, attention heads 12, MLP ratio 4, axial temporal attention and Fourier positional encoding.
Diffusion time is supplied as a spatially broadcast conditioning channel. 76M parameters.

\paragraph{Training.}
AdamW with learning rate $5 \times 10^{-4}$, cosine-annealed per optimizer step to $1\%$ of its initial value, gradient-norm clipping at 10, and batch size 8 (4 for the Euler transformer).
Weight decay is $10^{-3}$ for the U-Nets and zero for the transformers. 
We train for 5 epochs on Euler and shear flow, and 10 on PlanetSWE.
Training uses no gradient accumulation and processes approximately 1.62M, 0.95M, and 0.81M examples on Euler, PlanetSWE, and shear flow, respectively, for either architecture.

\paragraph{Assimilation.}
We draw the analysis by reversing the VP-SDE over 128 steps on a uniform grid in $t$. Each
predictor step 
is followed by three Langevin corrections 
using the score $s = -\epsilon_\theta/\sigma$, a per-sample step $\delta = \tau/\mathbb{E}[s^2]$ with $\tau = 0.05$. 

Observations are assimilated by guidance using
\begin{equation}
\widehat{\vx}_0 = \frac{\vz_t - \sigma(t)\,\epsilon_\theta(\vz_t, t, \vc_k)}{\mu(t)},
\end{equation}
and the effective observation variance
\begin{equation}
\sigma_{\mathrm{obs}}^2 + \gamma \left(\frac{\sigma(t)}{\mu(t)}\right)^{\!2},
\qquad \sigma_{\mathrm{obs}} = 0.01, \quad \gamma = 0.01.
\end{equation}
Here, $\sigma_{\mathrm{obs}}^2\mI$ corresponds to the observation-error covariance $\mR$ in normalized units. For noiseless observations, $\sigma_{\mathrm{obs}}$ specifies an assumed error scale that controls observation guidance
For noisy-observation experiments, \(\sigma_{\mathrm{obs}}\) is set to the corresponding noise level \(\alpha\).
The analysis is from a single guided draw.

\subsection{FlowDAS}
\label{app:flowdas}
Based on FlowDAS~\citep{chen2026flowdas}.
Training again uses the two-frame history
$\vh_k=(\vx_{k-1},\vx_k)$ and target $\vx_{k+1}$.
Let $\vx_0=\vx_k$, $\vx_1=\vx_{k+1}$, $t\sim\mathcal{U}(0,1)$, and $\boldsymbol{\epsilon}\sim\mathcal{N}(0,\mathbf{I})$.
The stochastic interpolant is
\begin{equation}
\vx_t=(1-t)\vx_0+t^2\vx_1
+\sqrt{t}\,(1-t)\boldsymbol{\epsilon},
\end{equation}
and the implemented drift target is
\begin{equation}
\mathbf{R}_t =-\vx_0+2t\,\vx_1 \sqrt{t}\,\boldsymbol{\epsilon}.
\end{equation}
The drift is trained by regression onto this target, conditioned on the full history window:
\begin{equation}
\mathcal{L}_{\mathrm{FlowDAS}} = \mathbb{E}_{t,\boldsymbol{\epsilon}}
\left[
\left\|
b_\theta(\vx_t,t;\vh_k)-\mathbf{R}_t
\right\|_2^2
\right].
\end{equation}

\paragraph{Architecture.}
Similar to the CRPS-trained ViT.
Patch size 8, embedding dimension 768, depth 8, 12 attention
heads, MLP ratio 4, axial temporal attention and Fourier
positional encoding.
Interpolant time is supplied as a spatially broadcast conditioning
channel.
76M parameters.

\paragraph{Training.}
AdamW with learning rate $5\times10^{-4}$, cosine learning rate
schedule, gradient-norm clipping at 10, and batch size 8
(4 for the Euler transformer).
Weight decay is $10^{-3}$ for the U-Nets and zero for the
transformers.
We train for 5 epochs on Euler and shear flow, and 10 on PlanetSWE.
Training uses no gradient accumulation and processes the same number
of examples as SDA for each dataset and architecture.

\paragraph{Assimilation and Guidance.}
We follow the FlowDAS repository's guidance implementation, with a
few modifications. Note that the original implementation in the
FlowDAS repository diverges from derivations in the FlowDAS paper. \\

\noindent
\textit{Guidance Update.}
For notational simplicity, we suppress the fixed history conditioning $\vh_k$ and write $b_\theta(\vx_t,t)$ for $b_\theta(\vx_t,t;\vh_k)$ throughout the assimilation procedure.
Let $t\in[0,1]$ denote transition time,
$\vx_t\in\mathbb{R}^d$ the current state, and
$b_\theta(\vx_t,t)$ the learned drift.
Let $\vy\in\mathbb{R}^M$ be the endpoint observation and
$\mathcal H$ the observation operator. The sampling SDE is
\begin{equation}
\mathrm d\mathbf{X}_t
=b_\theta(\mathbf{X}_t,t)\,\mathrm dt
+(1-t)\,\mathrm d\mathbf{W}_t.
\end{equation}
Our implementation uses an Euler-Maruyama proposal and subtracts
the gradient of an endpoint residual loss, scaled by the time step:
\begin{align}
\vx_{\mathrm{prop}}
&=\vx_t+b_\theta(\vx_t,t)\Delta t
 +(1-t)\sqrt{\Delta t}\,\boldsymbol{\eta}_t, \\
&\boldsymbol{\eta}_t 
\sim\mathcal N(0,\mathbf{I}_d),
\label{eq:overview-proposal}\\
\vx_{t+\Delta t}
&=\vx_{\mathrm{prop}}
-\zeta\Delta t\,\nabla_{\vx_t}L_t(\vx_t,\vy),
\label{eq:overview-update}
\end{align}
where $\zeta$ is the guidance rate. To evaluate
$\nabla_{\vx_t}L_t(\vx_t,\vy)$, we use a Monte Carlo endpoint
estimator. \newline

\noindent
\textit{Predictor-corrector endpoint estimation.}
The original FlowDAS Navier--Stokes/weather implementation uses a
predictor-corrector scheme to construct endpoint samples and compute
residuals with respect to the observation $\vy$.
Define
$\rho(t)=\frac{2}{3}-\sqrt{t}+\frac{1}{3}t^{3/2}$.
Their predictor-corrector scheme is
\begin{equation}
\begin{aligned}
\widetilde{\vx}
&=\vx_t+(1-t)b_\theta(\vx_t,t)
+\rho(t)\boldsymbol{\epsilon}_0,\\
\overline{\mathbf{b}}_1
&=b_\theta(\widetilde{\vx},1),
\qquad
\boldsymbol{\epsilon}_0
\sim\mathcal{N}(0,\mathbf{I}_d).
\end{aligned}
\end{equation}
The endpoint samples are
\begin{equation}
\begin{aligned}
\widehat{\vx}_1^{(j)}
&=\vx_t+\frac{1-t}{2}
  \bigl[b_\theta(\vx_t,t)+\overline{\mathbf{b}}_1\bigr]
  +\rho(t)\boldsymbol{\epsilon}_j,\\
&\qquad j=1,\ldots,J,\quad
\boldsymbol{\epsilon}_j
\overset{\mathrm{iid}}{\sim}\mathcal{N}(0,\mathbf{I}_d).
\end{aligned}
\end{equation}
where $J$ is the number of endpoint samples. We modified the
predictor-corrector scheme to use shared noise and sample-specific
terminal drift evaluation. The modified scheme is
\begin{equation}
\begin{aligned}
\widetilde{\vx}_j
&=\vx_t+(1-t)b_\theta(\vx_t,t)+\boldsymbol{\xi}_j,\\
\boldsymbol{\xi}_j
&=\sqrt{\frac{(1-t)^3}{3}}\,\boldsymbol{\epsilon}_j,
\qquad
\boldsymbol{\epsilon}_j
\overset{\mathrm{iid}}{\sim}\mathcal{N}(0,\mathbf{I}_d).
\end{aligned}
\end{equation}

\begin{equation}
\begin{aligned}
\widehat{\vx}_1^{(j)}
&=\vx_t+\frac{1-t}{2}
  \bigl[b_\theta(\vx_t,t)
  +b_\theta(\widetilde{\vx}_j,t_\star)\bigr]
  +\boldsymbol{\xi}_j,\\
t_\star
&=\max\{1-\varepsilon,t\},
\qquad 0<\varepsilon\ll1
\quad\text{(fixed constant)}.
\end{aligned}
\end{equation}
The updated noise scale follows directly from the It\^o isometry
applied to each component $W_s^{(k)}$ of the $d$-dimensional
Brownian motion, for $k=1,\ldots,d$:
\begin{equation}
\mathbb E\!\left[
\left(\int_t^1(1-s)\,\mathrm dW_s^{(k)}\right)^2
\right]
=\int_t^1(1-s)^2\,\mathrm ds
=\frac{(1-t)^3}{3}.
\end{equation}

\noindent
\textit{Loss gradient.}
For each endpoint sample, the observation residual is
\begin{equation}
\vr_j(\vx_t)
=\mathcal H\bigl(\widehat{\vx}_1^{(j)}(\vx_t)\bigr)-\vy
\in\mathbb{R}^M.
\end{equation}
For isotropic Gaussian observation noise with standard deviation
$\sigma_{\mathrm{obs}}$, the Monte Carlo negative log-likelihood,
up to an additive constant, is
\begin{equation}
\ell_t(\vx_t)
=-\log\left[
\frac1J\sum_{j=1}^J
\exp\!\left(
-\frac{\|\vr_j(\vx_t)\|_2^2}
{2\sigma_{\mathrm{obs}}^2}
\right)
\right].
\end{equation}
Differentiating with the random draws held fixed gives normalized
weights:
\begin{align}
\nabla_{\vx_t}\ell_t
&=\frac{1}{2\sigma_{\mathrm{obs}}^2}
  \sum_{j=1}^J w_j
  \nabla_{\vx_t}\|\vr_j\|_2^2,\\
w_j
&=\frac{
\exp[-\|\vr_j\|_2^2/(2\sigma_{\mathrm{obs}}^2)]
}{
\sum_{k=1}^J
\exp[-\|\vr_k\|_2^2/(2\sigma_{\mathrm{obs}}^2)]
},\\
\nabla_{\vx_t}\|\vr_j\|_2^2
&=2\left(
\frac{\partial\vr_j}{\partial\vx_t}
\right)^{\!\top}\vr_j.
\end{align}
Following the residual-norm normalization used in Diffusion Posterior
Sampling (DPS), the squared-residual gradient of each endpoint
is divided by its regularized residual norm
$\sqrt{\|\vr_j\|_2^2+\delta}$.
We also scale the loss by $\sqrt M$ to compensate for coordinate
scaling of the unsquared norm.
The weights are held fixed during differentiation, and overall
constants are absorbed into the guidance rate $\zeta$.
The implemented loss gradient is
\begin{equation}
\begin{aligned}
\nabla_{\vx_t}L_t
&=\sqrt{M}\sum_{j=1}^J w_j
\left(
\frac{\partial\vr_j}{\partial\vx_t}
\right)^{\!\top}
\frac{\vr_j}{\sqrt{\|\vr_j\|_2^2+\delta}},\\
&\qquad \delta=10^{-12}.
\end{aligned}
\end{equation}

\noindent
\textit{Mean-residual guidance.}
As an alternative to the weighted residual loss, following FlowDAS,
we average the endpoint residuals before taking their norm.
Our implementation takes a separate norm for each particle rather
than one global batch norm. For each particle, the mean-residual
loss is
\begin{equation}
\begin{aligned}
\overline{\vr}(\vx_t,\vy)
&=\frac{1}{J}\sum_{j=1}^J\vr_j(\vx_t),\\
L_{\mathrm{m},t}(\vx_t,\vy)
&=\sqrt{M}\,
\sqrt{\|\overline{\vr}(\vx_t,\vy)\|_2^2+\delta}.
\end{aligned}
\end{equation}
With the random draws held fixed, its gradient is
\begin{equation}
\nabla_{\vx_t}L_{\mathrm m,t}(\vx_t,\vy)
=\frac{\sqrt M}{J}\sum_{j=1}^J
\left(
\frac{\partial\vr_j}{\partial\vx_t}
\right)^{\!\top}
\frac{\overline{\vr}}
{\sqrt{\|\overline{\vr}\|_2^2+\delta}}.
\end{equation}
This gradient is used in \eqref{eq:overview-update} with the same
endpoint samples and time-step scaling.\newline

\noindent
\textit{Parameters.}
Starting from $\vx_0=\vx_k$, we integrate the transition on a
uniform 128-point grid in $t$, with $\Delta t=1/127$.
We use $J=4$ endpoint draws ($J=2$ on Euler due to GPU memory),
$\zeta=0.3$ ($\zeta=1$ on Euler), and
$\sigma_{\mathrm{obs}}=0.01$ in normalized units.
For noisy-observation experiments, $\sigma_{\mathrm{obs}}$ is set
to the noise level $\alpha$.
Each analysis is a single sample (ensemble size 1).

\section{Figures}




\begin{figure*}[p] 
\centering 
\begin{subfigure}{0.75\linewidth} 
\centering 
\includegraphics[width=\linewidth]{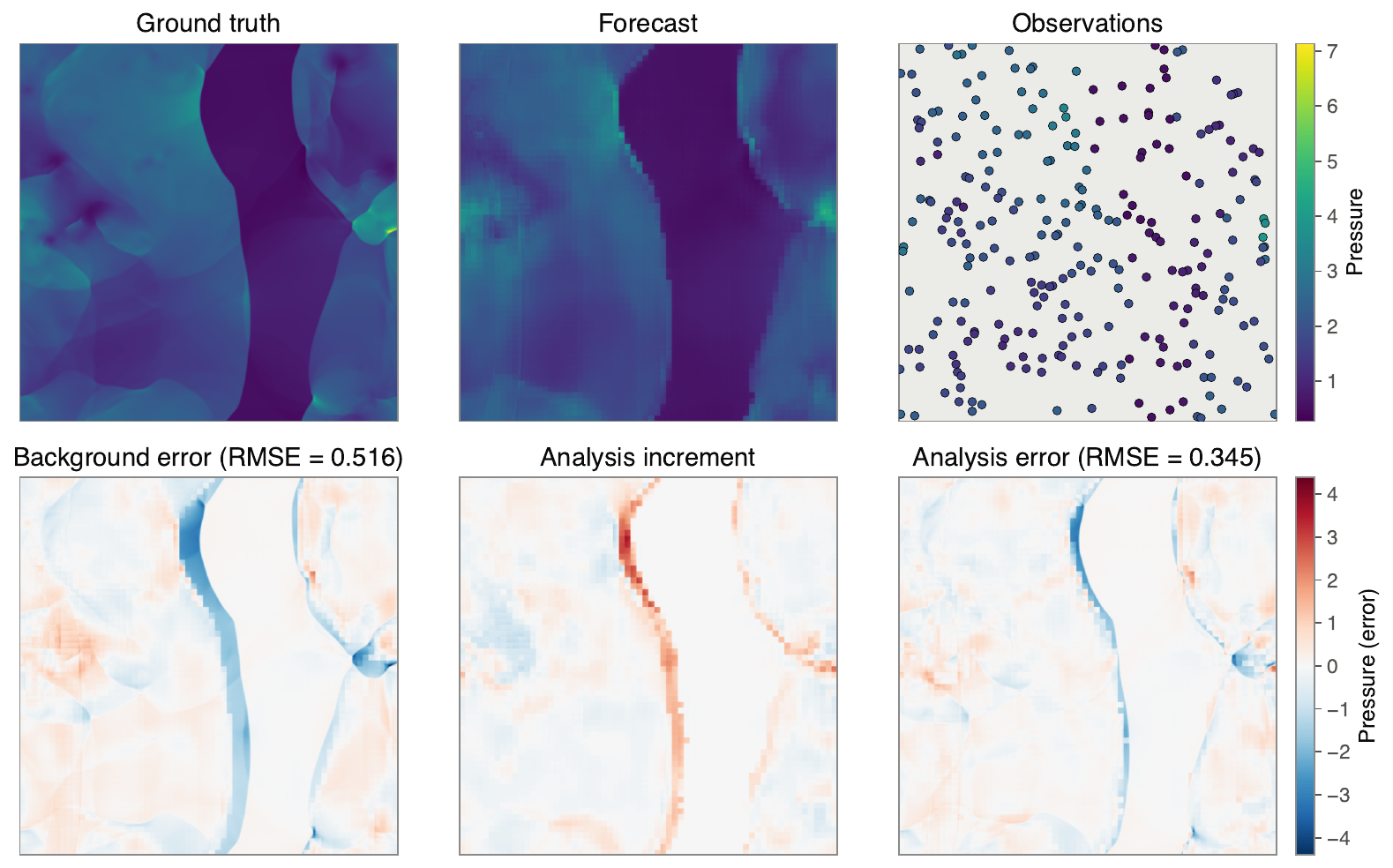} \caption{Euler} 
\label{fig:sparse_euler} 
\end{subfigure} \vspace{0.5em} 
\begin{subfigure}{0.75\linewidth} 
\centering 
\includegraphics[width=\linewidth]{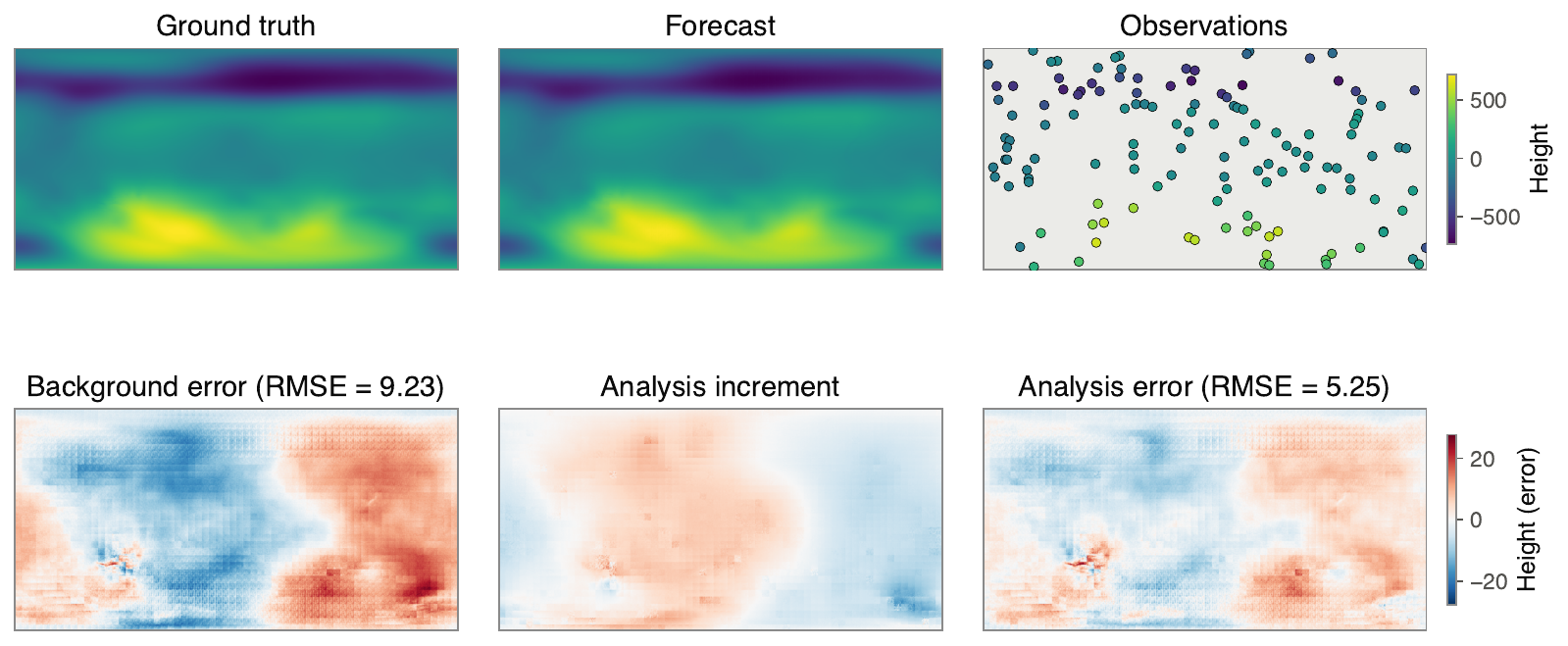} 
\caption{PlanetSWE} 
\label{fig:sparse_planetswe} \end{subfigure} 
\vspace{0.5em} 
\begin{subfigure}{0.75\linewidth} 
\centering 
\includegraphics[width=\linewidth]{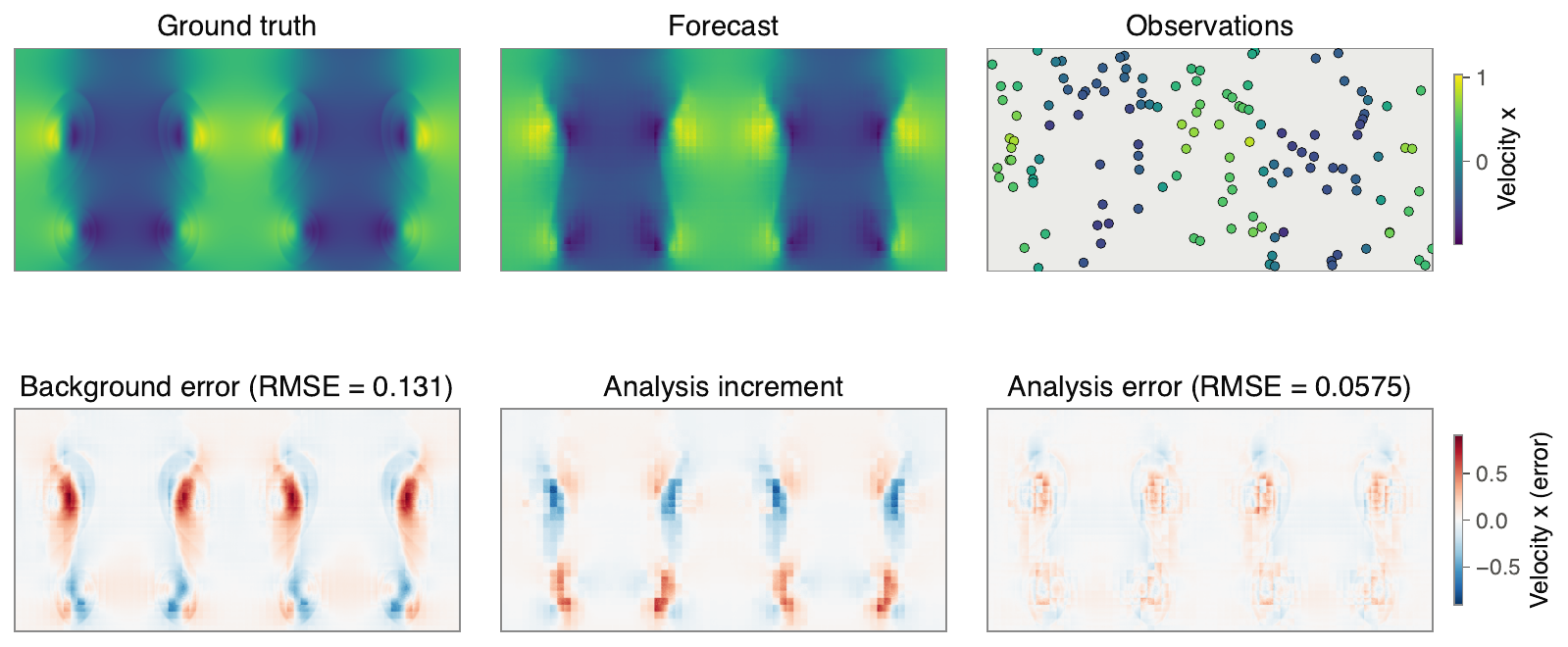} \caption{Shear flow} 
\label{fig:sparse_shear} 
\end{subfigure} 
\caption{ Representative CRPS-Var one-step ahead analyses for (a) Euler, (b) PlanetSWE, and (c) Shear flow at 0.1\% observation density and noise level $\alpha=0$ (noiseless observations). Observations have been enlarged for visualization; each observation is a single pixel. Background error is another term for forecast error.} 
\label{fig:sparse_examples} \end{figure*}

\begin{figure*}[p] 
\centering 
\begin{subfigure}{0.75\linewidth} 
\centering 
\includegraphics[width=\linewidth]{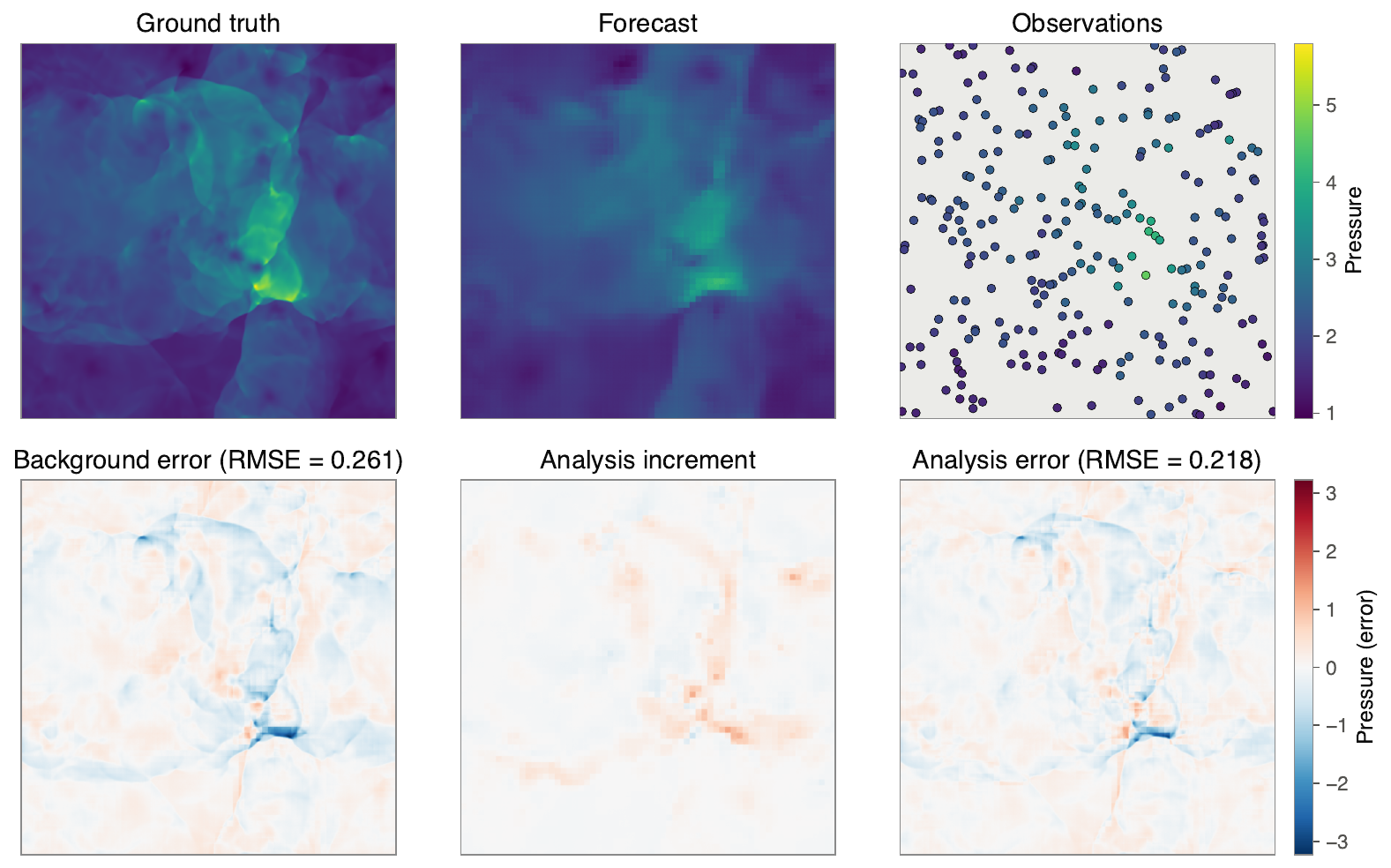} \caption{Euler} 
\label{fig:snoisy_euler} 
\end{subfigure} \vspace{0.5em} 
\begin{subfigure}{0.75\linewidth} 
\centering 
\includegraphics[width=\linewidth]{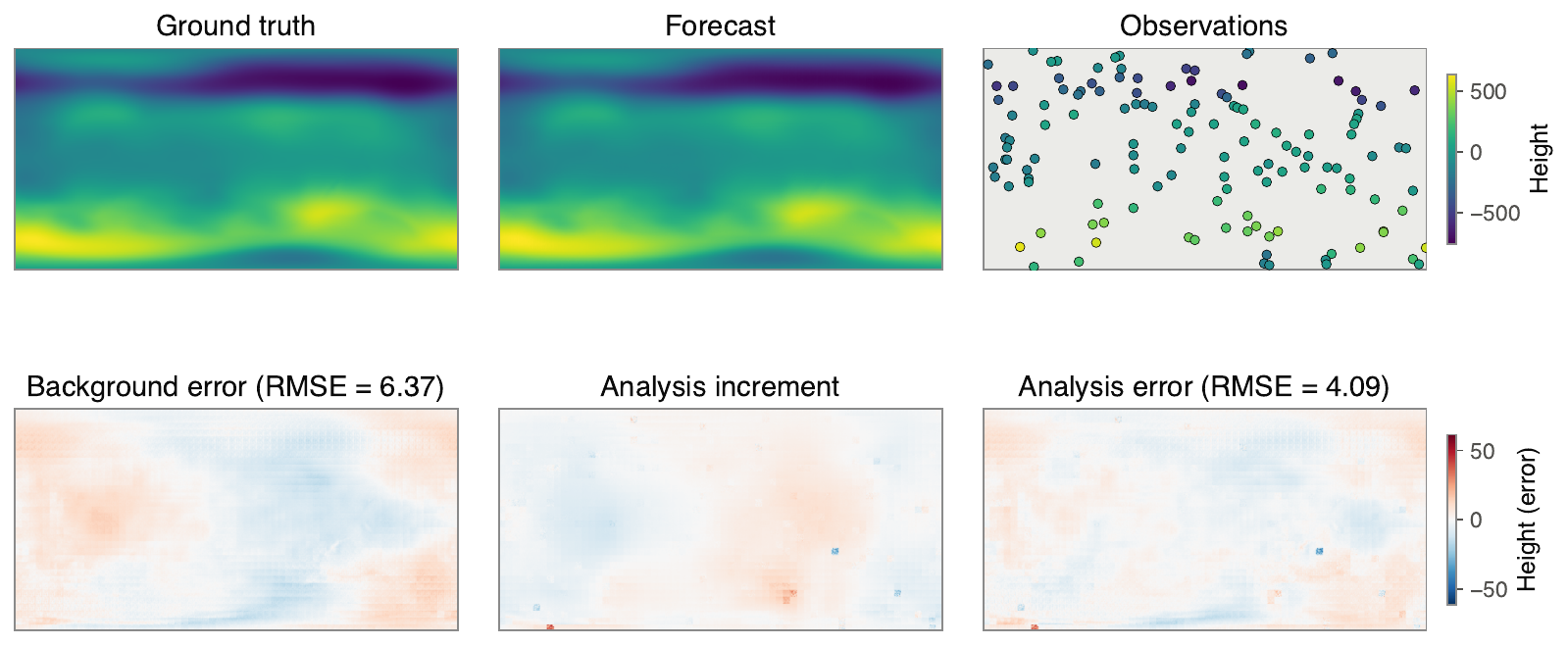} 
\caption{PlanetSWE} 
\label{fig:noist_planetswe} \end{subfigure} 
\vspace{0.5em} 
\begin{subfigure}{0.75\linewidth} 
\centering 
\includegraphics[width=\linewidth]{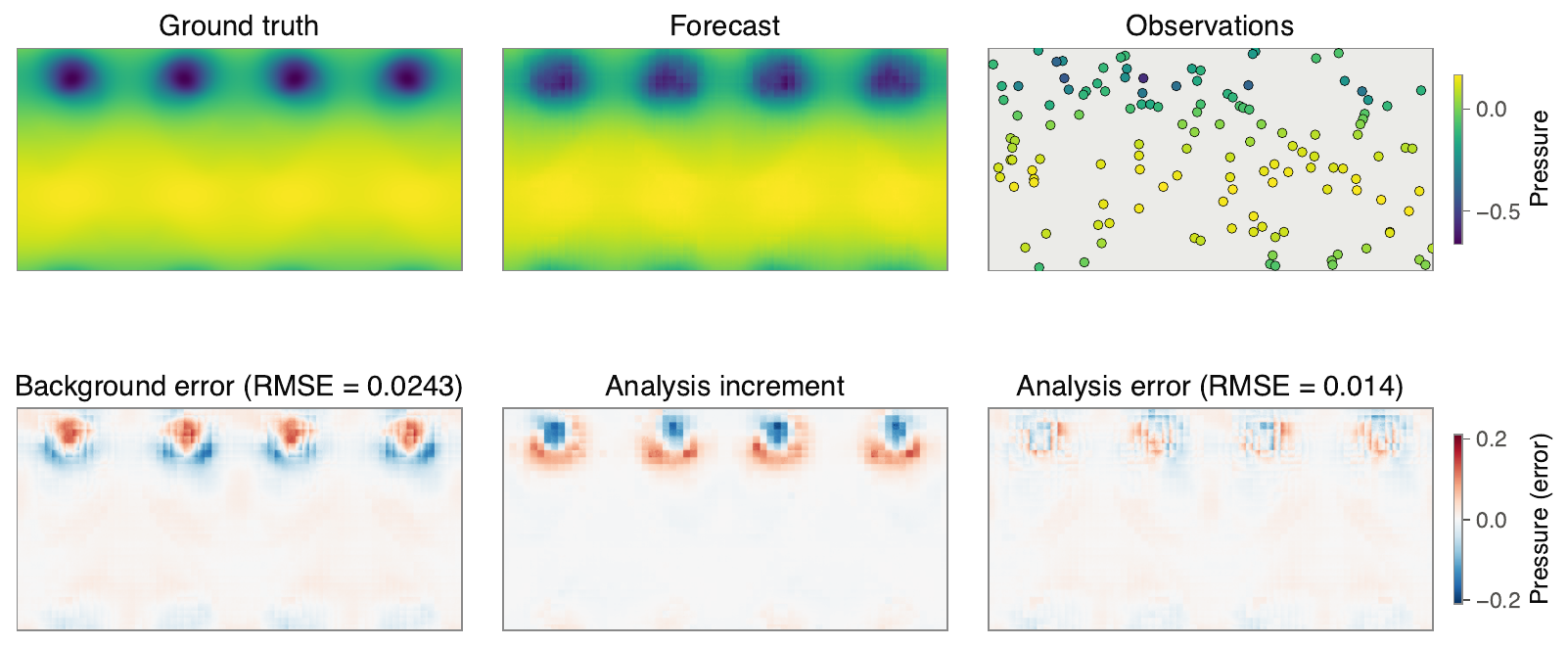} \caption{Shear flow} 
\label{fig:noisy_shear} 
\end{subfigure} 
\caption{ Representative CRPS-Var analyses for (a) Euler, (b) PlanetSWE, and (c) Shear flow at 0.1\% observation density and alpha = 0.1. Observations have been enlarged for visualization; each observation is a single pixel.
Background error is another term for forecast error.} 
\label{fig:noisy_examples} \end{figure*}

\
\begin{figure*}[p] 
\centering 
\includegraphics[width=0.75\linewidth]{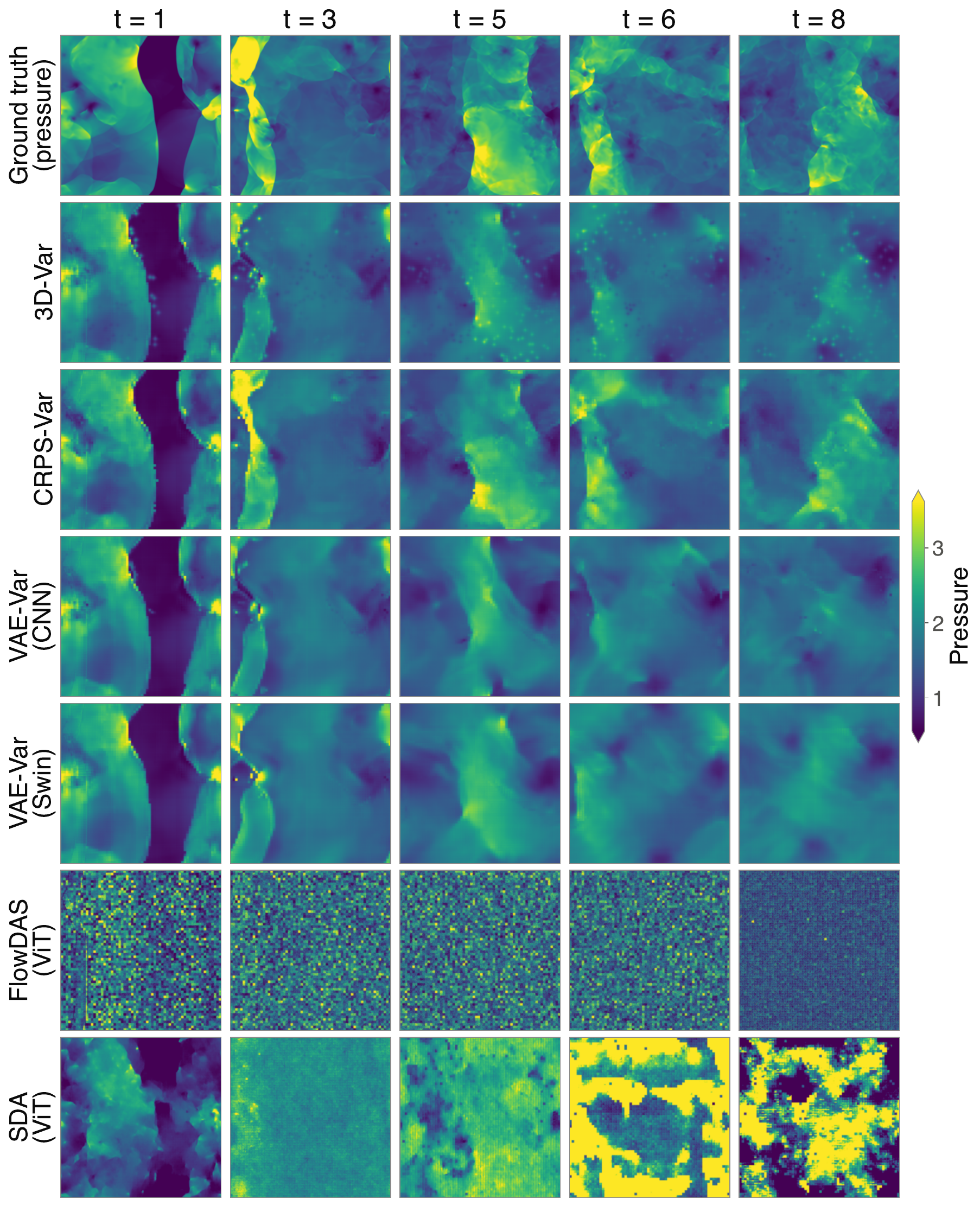} 
\caption{ Comparison of assimilation techniques on an autoregressive rollout of the Euler system at 0.1\% observation density with noiseless observations. 
Here, $t=1$ denotes the first assimilated prediction, initialized from the two historical states at $t=-1$ and $t=0$.
Conditional SDA and FlowDAS received $2.5\times$ as much training exposure as the CRPS model, and all use a matched vision transformer backbone.} 
\label{fig:euler_technique_matrix} 
\end{figure*}

\begin{figure*}[p] 
\centering 
\includegraphics[width=0.75\linewidth]{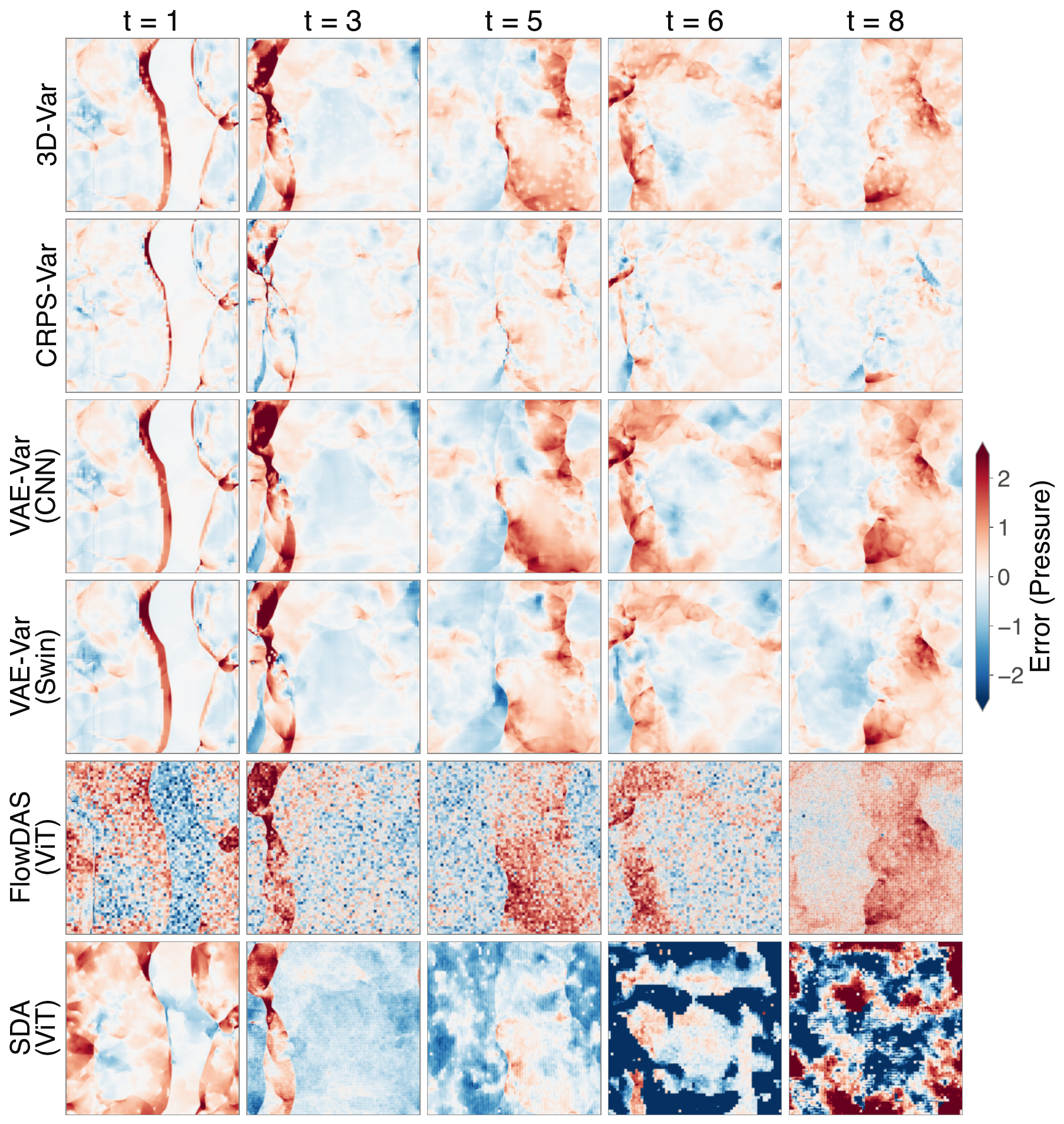} 
\caption{ Comparison of assimilation techniques on an autoregressive rollout of the Euler system at 0.1\% observation density and noiseless observations.
Conditional SDA and FlowDAS received $2.5\times$ as much training exposure as the CRPS model, and all use a matched vision transformer backbone.
} 
\label{fig:euler_technique_error_matrix} 
\end{figure*}

\begin{figure*}[p] 
\centering 
\includegraphics[width=0.75\linewidth]{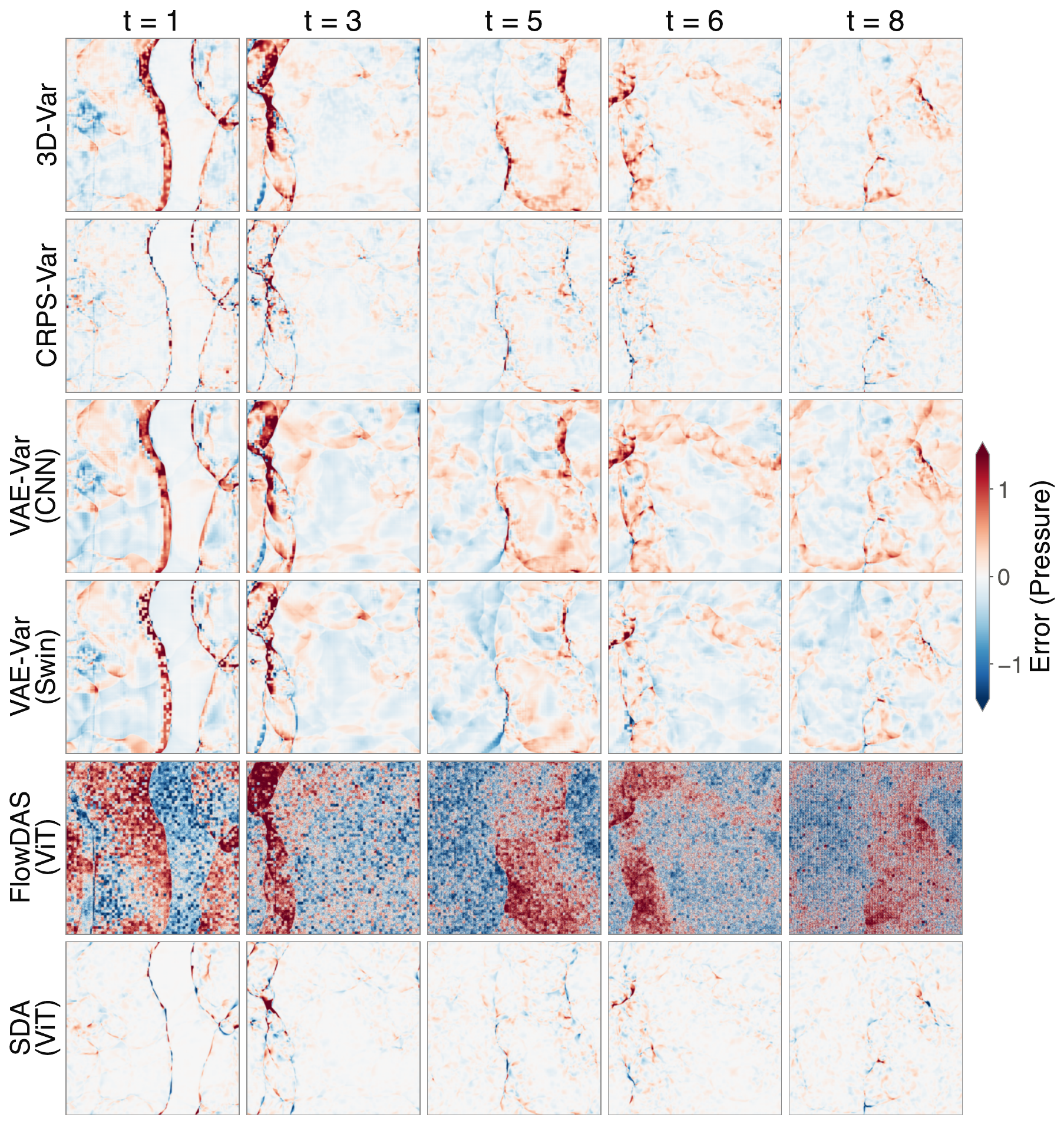} 
\caption{ Comparison of assimilation techniques on an autoregressive rollout of the Euler system at 1\% observation density and noiseless observations. 
Conditional SDA outperform CRPS-Var in this setting; CRPS-Var outperforms all others.
Conditional SDA and FlowDAS received $2.5\times$ as much training exposure as the CRPS model, and all use a matched vision transformer backbone.
} 
\label{fig:euler_technique_error_matrix_1percent} 
\end{figure*}

\begin{figure*}[p] 
\centering 
\includegraphics[width=\linewidth]{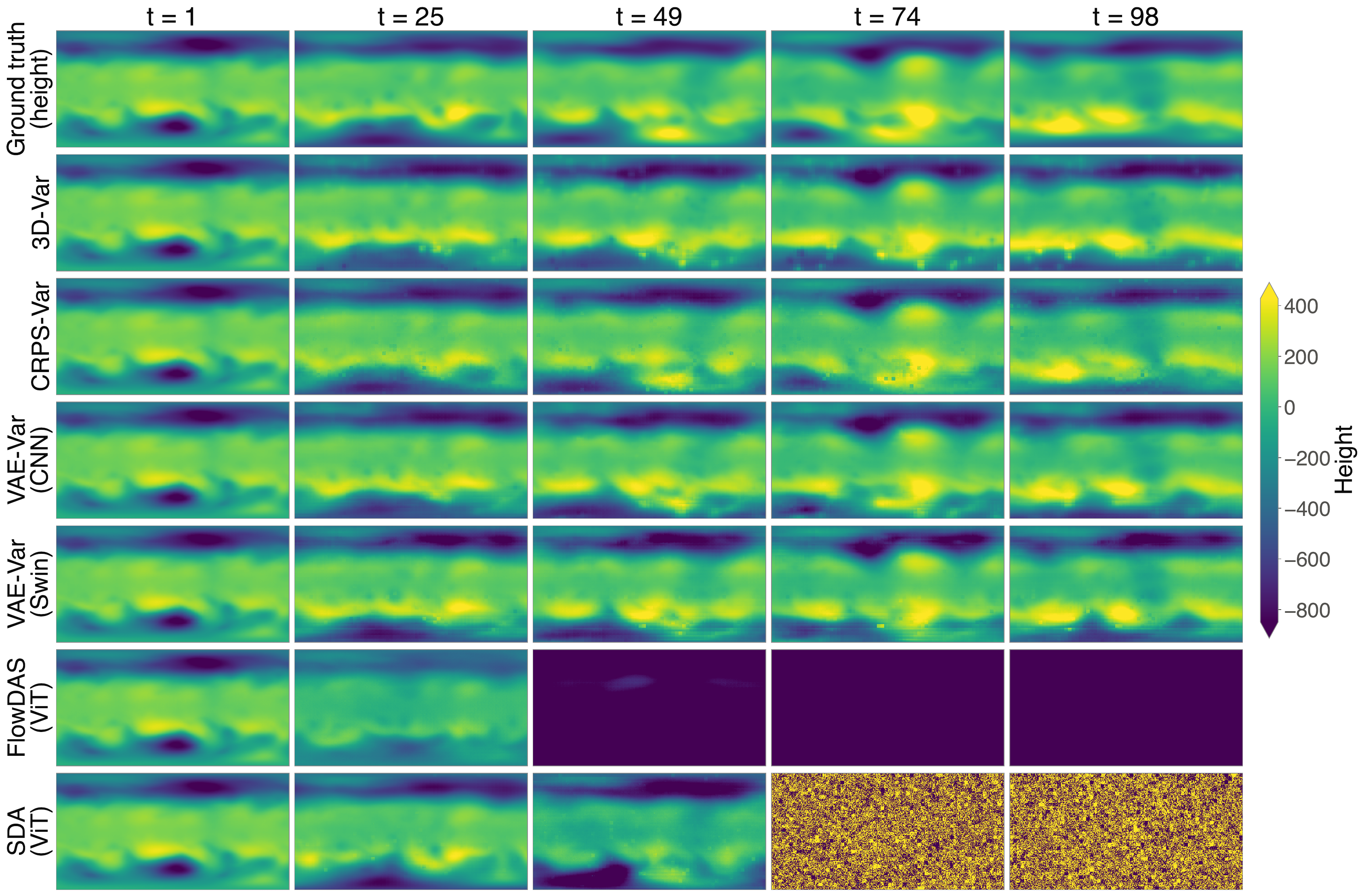} 
\caption{ Comparison of assimilation techniques on an autoregressive rollout of PlanetSWE at 0.1\% observation density and noiseless observations. 
Here, $t=1$ denotes the first assimilated prediction, initialized from the two historical states at $t=-1$ and $t=0$.
Color values have been clipped for visualization: bright yellow indicates large positive values and dark blue indicates large negative values. 
DA with FlowDAS and conditional SDA at 0.1\% observation density become unstable after long autoregressive rollouts. 
Recall that conditional SDA and FlowDAS received $1.5\times$ as much training exposure as the CRPS model, and all use a matched vision transformer backbone.
} 
\label{fig:planetswe_technique_matrix} 
\end{figure*}

\begin{figure*}[p] 
\centering 
\includegraphics[width=\linewidth]{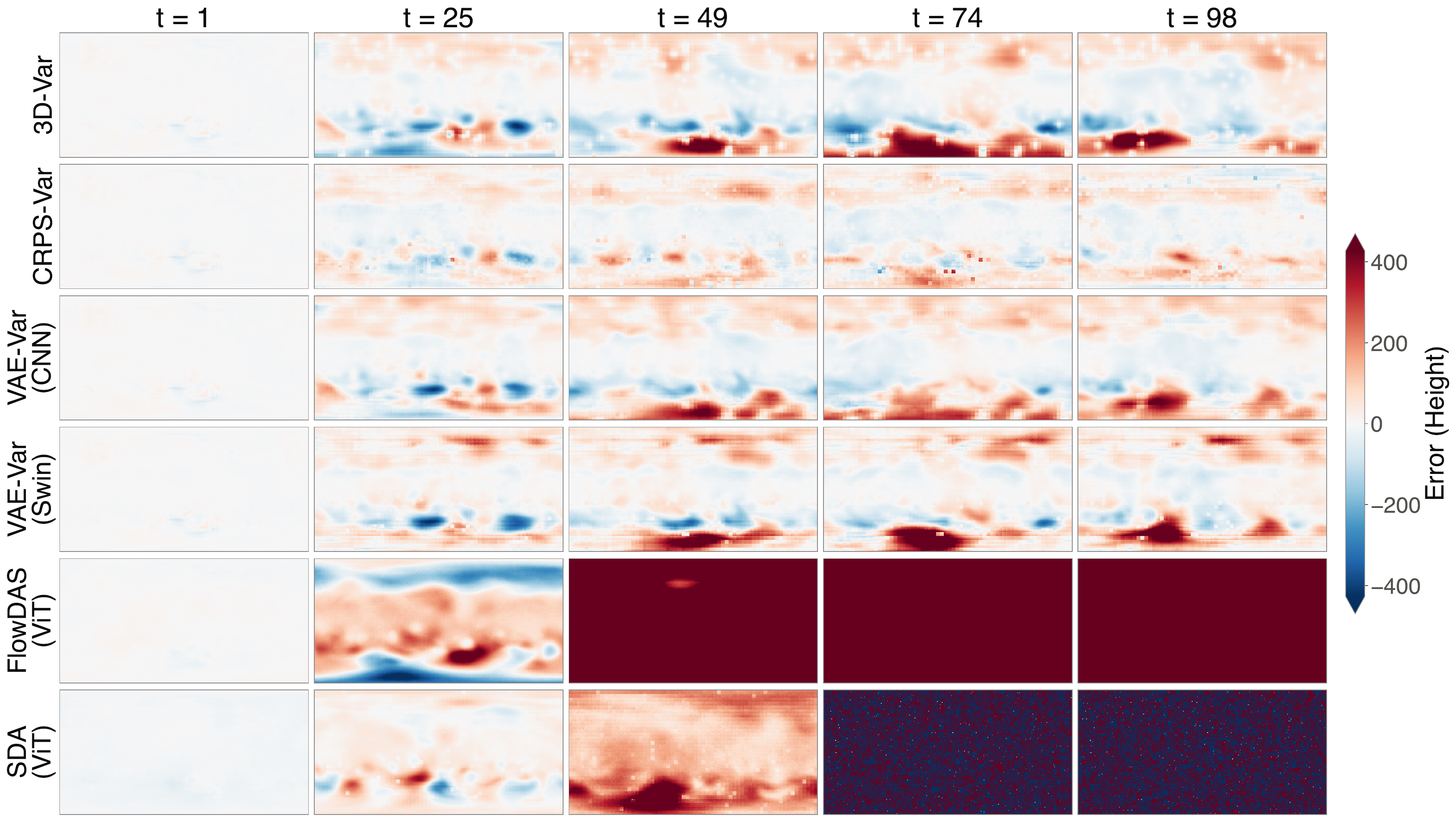} 
\caption{ Comparison of assimilation techniques on an autoregressive rollout of the PlanetSWE system at 0.1\% observation density and noiseless observations. 
Color values have been clipped for visualization: dark red indicates large positive values, dark blue indicates large negative values, and gray indicates that NaN values were encountered.
DA with FlowDAS and conditional SDA with 0.1\% observation density become unstable after long autoregressive rollouts. 
Recall that conditional SDA and FlowDAS received $1.5\times$ as much training exposure as the CRPS model, and all use a matched vision transformer backbone.
CRPS-Var outperforms all methods at this observation density.
} 
\label{fig:planetswe_technique_error_matrix} 
\end{figure*}

\begin{figure*}[p] 
\centering 
\includegraphics[width=\linewidth]{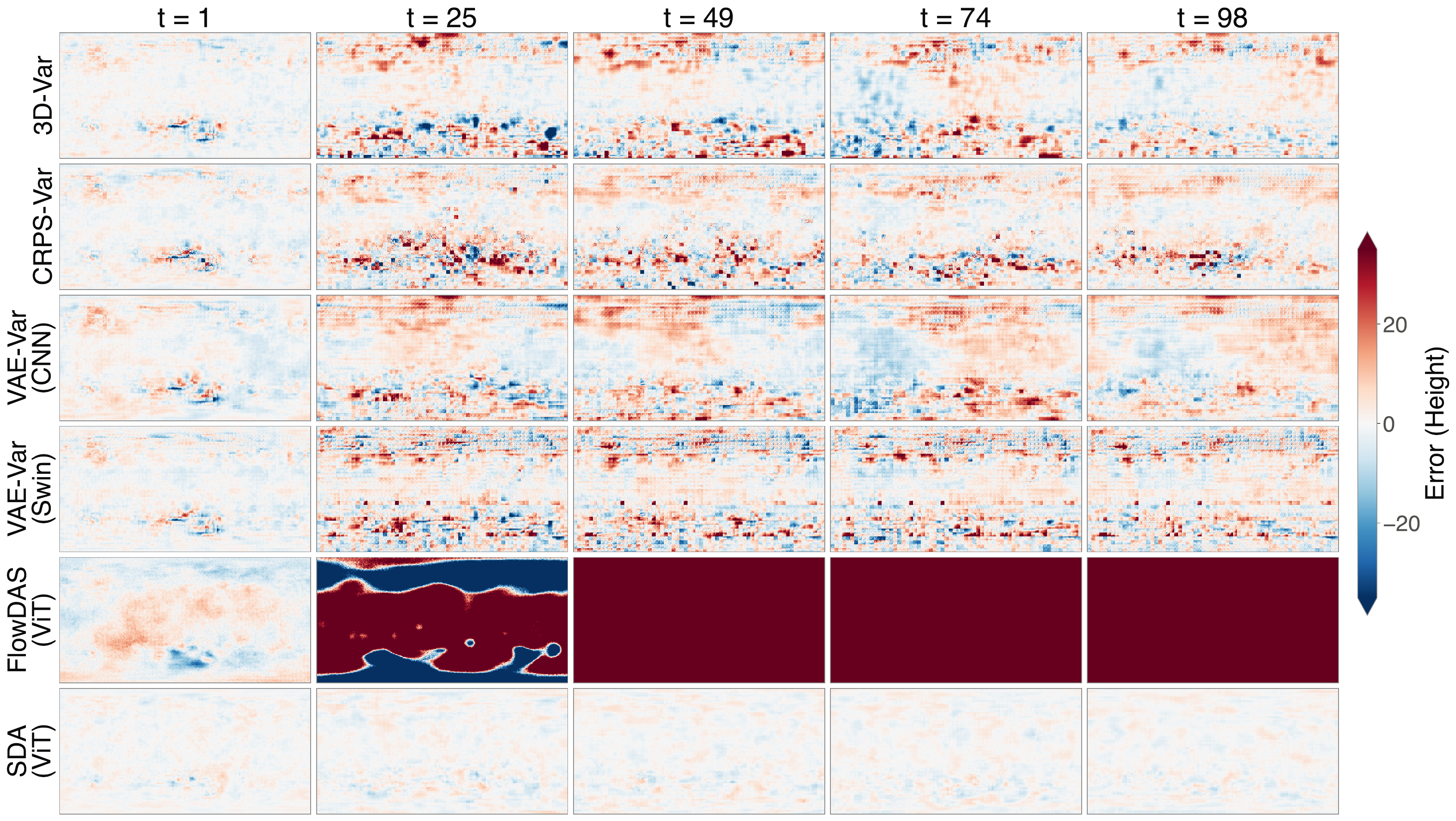} 
\caption{ Comparison of assimilation techniques on an autoregressive rollout of the PlanetSWE system at 1\% observation density. 
Color values have been clipped for visualization: dark red indicates large positive values, dark blue indicates large negative values, and gray indicates that NaN values were encountered.
DA with FlowDAS at 1\% observation density becomes unstable after long autoregressive rollouts.
Conditional SDA outperforms all other methods.
Recall that conditional SDA and FlowDAS received $1.5\times$ as much training exposure as the CRPS model, and all use a matched vision transformer backbone.} 
\label{fig:planetswe_technique_error_matrix_1p} 
\end{figure*}

\begin{figure*}[p] 
\centering 
\includegraphics[width=\linewidth]{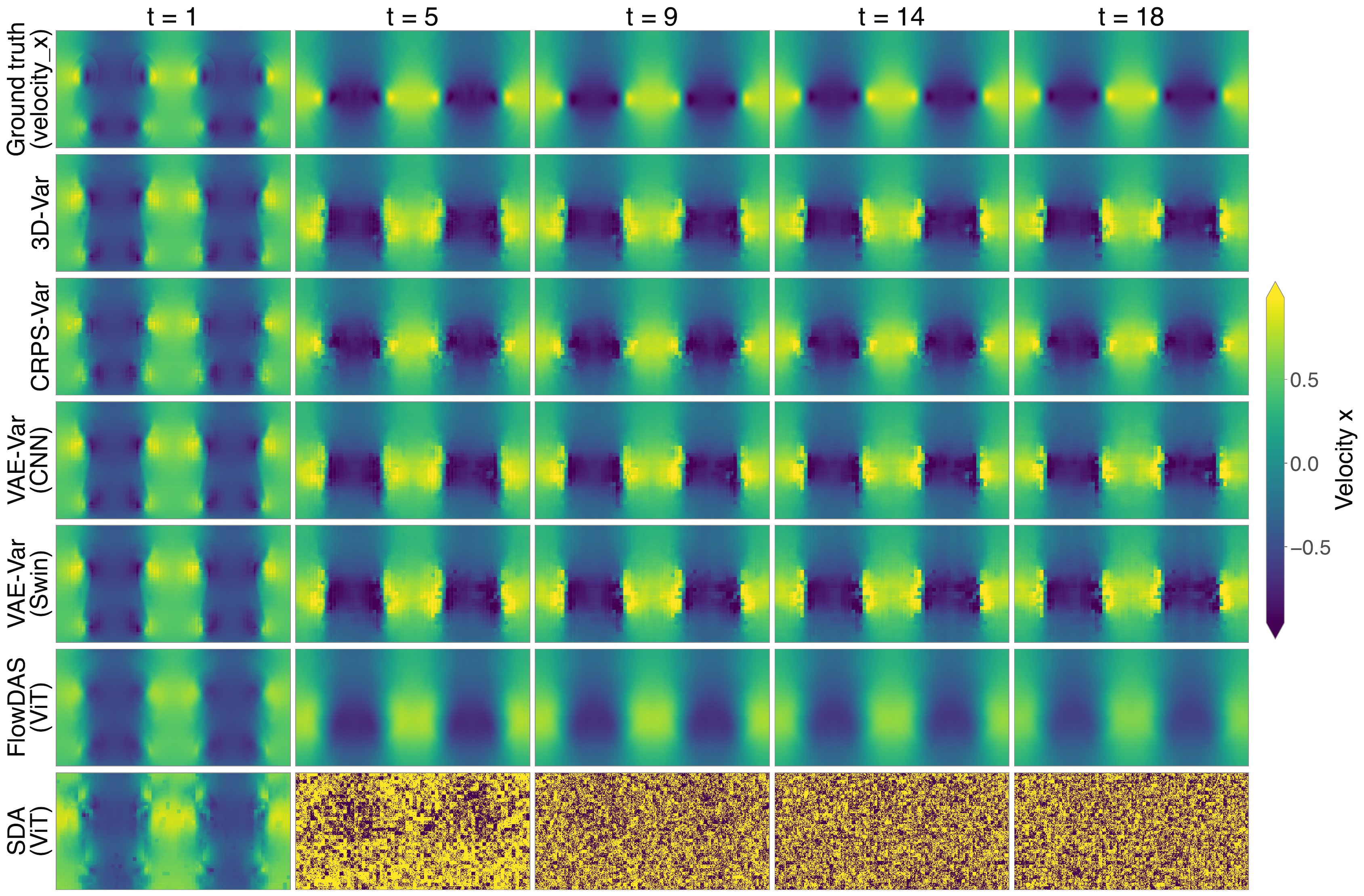} 
\caption{ Comparison of assimilation techniques on an autoregressive rollout of the shear flow system at 0.1\% observation density. 
Here, $t=1$ denotes the first assimilated prediction, initialized from the two historical states at $t=-1$ and $t=0$.
Color values have been clipped for visualization: bright yellow indicates large positive values, and dark blue indicates large negative values. 
DA with conditional SDA and 0.1\%  observation density becomes unstable after long autoregressive rollouts. 
CRPS-Var outperforms all methods at this setting.
Recall that conditional SDA and FlowDAS received $1.3\times$ as much training exposure as the CRPS model, and all use a matched vision transformer backbone.
} 
\label{fig:shearflow_technique_matrix} 
\end{figure*}

\begin{figure*}[p] 
\centering 
\includegraphics[width=\linewidth]{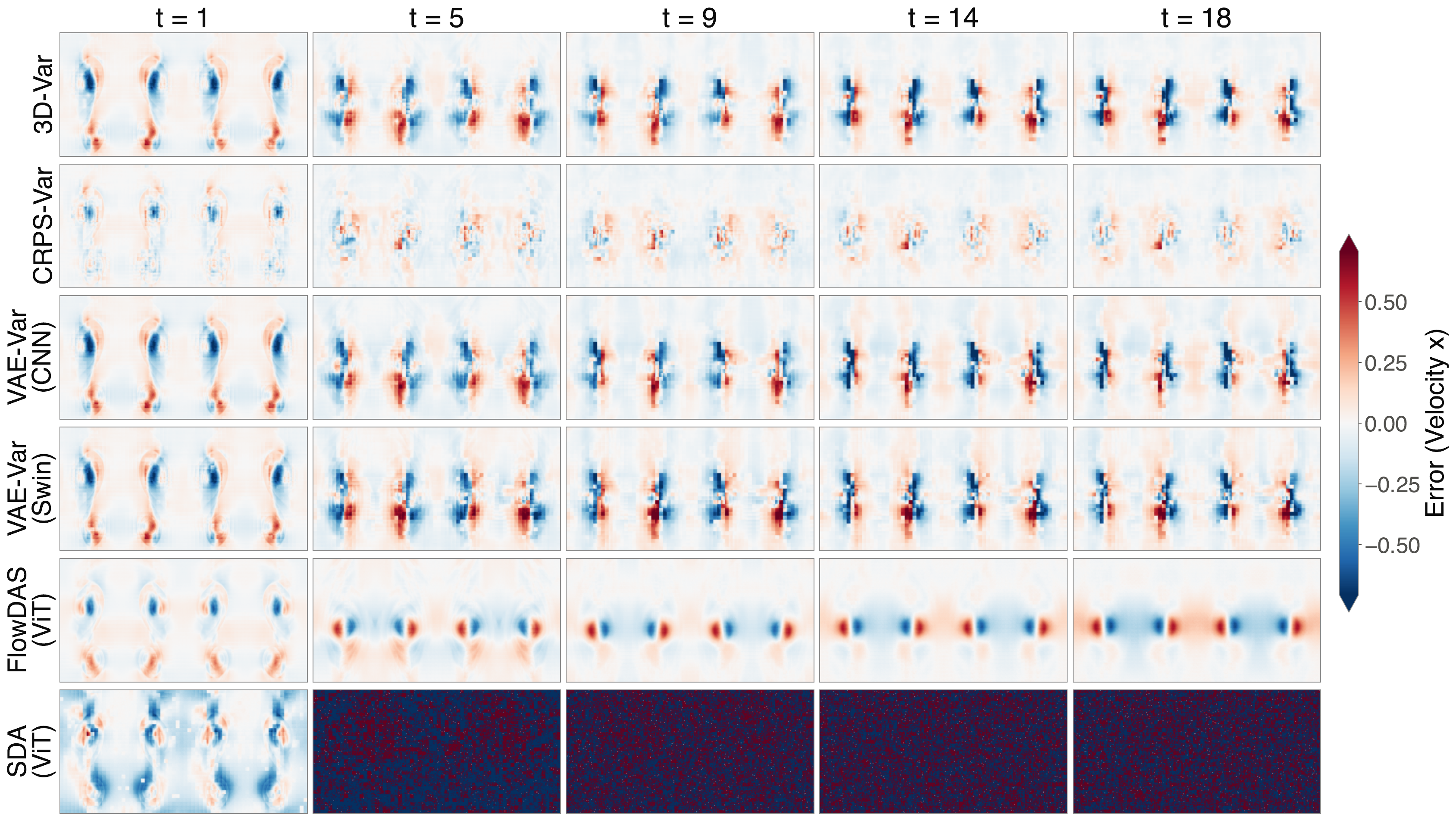} 
\caption{ Comparison of assimilation techniques on an autoregressive rollout of the shear flow system at 0.1\% observation density. 
Recall that conditional SDA and FlowDAS received $1.3\times$ as much training exposure as the CRPS model, and all use a matched vision transformer backbone.} 
\label{fig:shearflow_technique_error_matrix} 
\end{figure*}

\begin{figure*}[p] 
\centering 
\includegraphics[width=\linewidth]{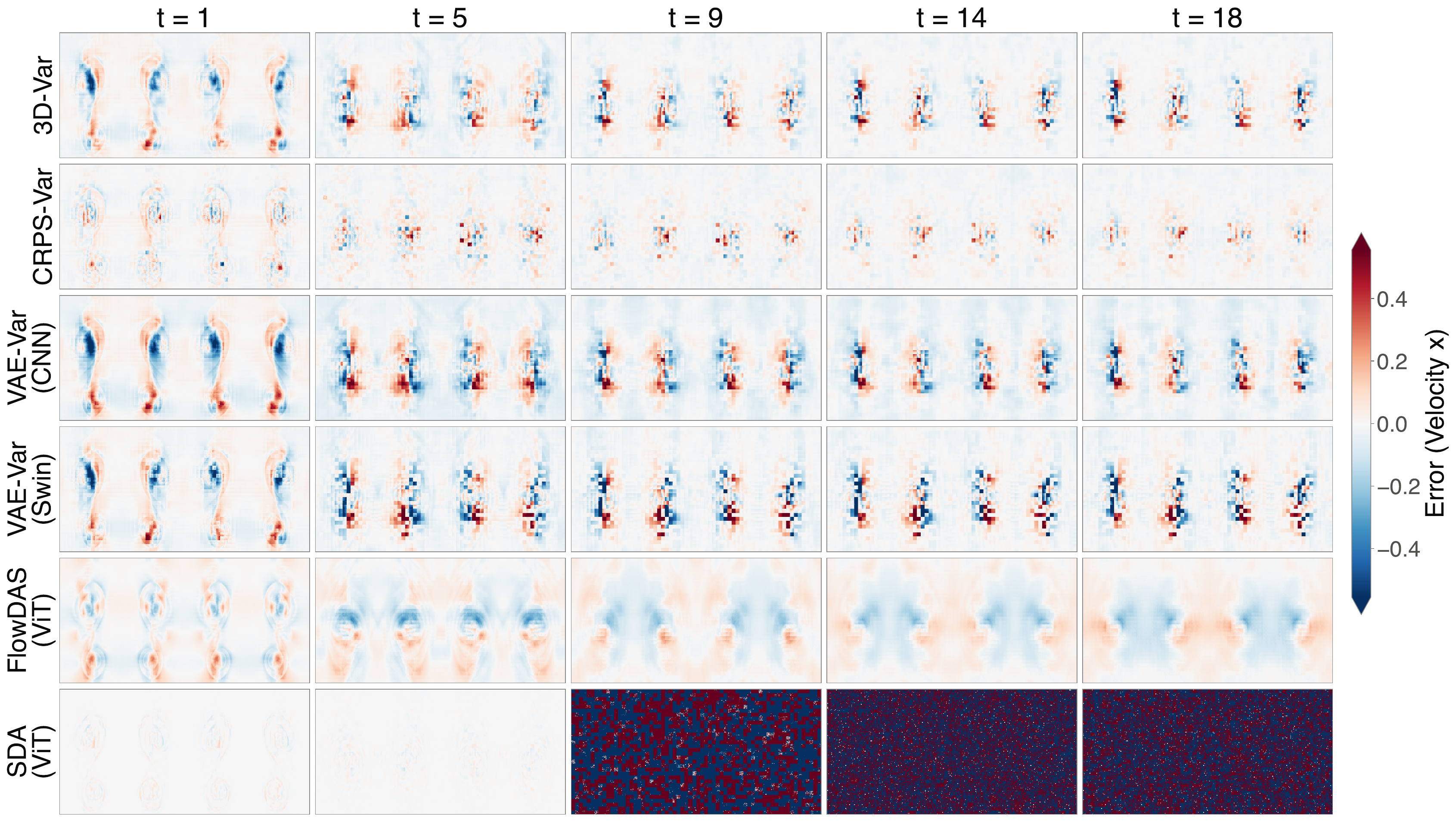} 
\caption{ Comparison of assimilation techniques on an autoregressive rollout of the shear flow system at 1\% observation density. 
Color values have been clipped for visualization: dark red indicates large positive values, and dark blue indicates large negative values.
DA with conditional SDA at 1\% observations becomes unstable after long autoregressive rollouts.
CRPS-Var outperforms all methods. 
Recall that conditional SDA and FlowDAS received $1.3\times$ as much training exposure as the CRPS model, and all use a matched vision transformer backbone.
} 
\label{fig:shearflow_technique_error_matrix_1p} 
\end{figure*}

\end{document}